\documentclass[preprint,12pt,authoryear]{elsarticle}
\usepackage[T1]{fontenc}
\usepackage{amsmath,amssymb,amsfonts}
\usepackage{booktabs}
\usepackage{array}
\usepackage{adjustbox}
\usepackage{graphicx}
\usepackage{xcolor}
\usepackage[flushleft]{threeparttable}
\usepackage[font=small,labelfont=bf]{caption}
\usepackage{tikz}
\usetikzlibrary{positioning,arrows.meta,fit,calc}
\usepackage{algorithm}
\usepackage{algpseudocode}
\usepackage{float}
\usepackage[section]{placeins}
\usepackage{flafter}
\usepackage[hidelinks]{hyperref}
\usepackage{xurl} %
\usepackage[a4paper,margin=2.5cm]{geometry}
\graphicspath{{./}}
\makeatletter
\newcommand\eswa@appendix{%
  \gdef\thesection{\@Alph\c@section}%
  \gdef\@seccntformat##1{\ifnum\pdfstrcmp{##1}{section}=0 \appendixname~\fi
    \csname the##1\endcsname\@seccntDot\hskip 0.5em}%
  \gdef\counterwithin##1##2{\@addtoreset{##1}{##2}}}
\g@addto@macro\appendix{\eswa@appendix}
\makeatother
\makeatletter
\let\ps@pprintTitle\ps@empty
\makeatother
\hypersetup{pdftitle={Detecting Co-Occurring Causes of Non-Stationarity with Statistical and Topological Features},pdfauthor={İsmail Güzel, Ceylan Yozgatlıgil}}
\begin{document}

\begin{frontmatter}
\title{Detecting Co-Occurring Causes of Non-Stationarity with Statistical and Topological Features}

\author[metu,msu]{İsmail Güzel}
\ead{iguzel@metu.edu.tr}
\author[metu]{Ceylan Yozgatlıgil}
\ead{ceylan@metu.edu.tr}
\affiliation[metu]{organization={Department of Statistics, Middle East Technical University},
  city={Ankara},
  country={Türkiye}}
\affiliation[msu]{organization={Department of Computational Mathematics, Science, and
  Engineering, Michigan State University},
  city={East Lansing},
  state={MI},
  country={USA}}

\begin{abstract}
In this study, we examine whether topological features help distinguish trends, structural
breaks, changes in volatility, and anomalies when they occur together in a time series. We
formulated the problem as a multi-label classification task and trained a binary detector for
each of eight mechanisms. Using 36{,}000 simulated series in 72 classes, we assessed how
detection accuracy varied with the number of co-occurring mechanisms. We compared models trained
on TSFresh features alone with models that also use summaries of persistent homology. The
comparisons controlled for the number of features and for local variability measured in the same
windows. In an independently generated sample, we focused on series with four co-occurring
mechanisms. Adding topological features increased mean balanced accuracy across the eight
detectors by 2.6 percentage points with logistic regression and 1.1 points with gradient
boosting. After adjustment for multiple testing, the overall gain remained significant for
logistic regression. For gradient boosting, only the gain for mean shifts remained significant.
In external simulations, the combined detectors outperformed single fixed-specification
classical tests at the 5\% level for every mechanism tested except variance shifts. Identifying
the complete set of mechanisms remained difficult, and false alarms were common on stationary
reference series. Overall, we found that adding topological features was most beneficial for
detecting volatility and mean shifts.
\end{abstract}

\end{frontmatter}

\section{Introduction}
\label{sec:intro}

Feature-based representations are a standard route to time series classification: a series is mapped to a vector of interpretable statistics, on which any classifier can be trained \citep{fulcher2017hctsa}. Which features to compute is a feature-engineering decision, and this paper considers it for a task in which several mechanisms can move a series away from a stationary reference process with constant conditional variance, and the aim is to identify which of them are present. Stochastic trends, deterministic trends, structural breaks, changing volatility, and anomalies affect different aspects of a series and may require different modeling decisions, so identifying them can guide model choice. Unit-root and stationarity tests assess particular hypotheses about the process, but their outcomes alone do not identify all mechanisms present. The question also arises outside econometrics: in hydrology and climate science, trends and shifts in observed records have undermined the assumption of stationarity on which water-management practice was built \citep{milly2008stationarity}.

Diagnosis becomes more difficult when mechanisms co-occur, because one can alter the response of a test designed for another. A structural break, for example, can make a trend-stationary series appear to contain a unit root \citep{perron1989great}. We treat this identification as a multi-label classification problem \citep{zhang2014review}: a series may carry several causes, and one binary detector per cause decides whether that cause is present. We study how well such detectors identify individual mechanisms in combination and whether topological features improve detection beyond established statistical features. We use \emph{cause} for a modeled mechanism or anomaly type, without implying a causal effect inferred from observations.

Several feature sets are available for this purpose. TSFresh extracts several hundred statistical features \citep{christ2018time}, catch22 selects 22 features from hctsa \citep{lubba2019catch22}, and MiniRocket uses responses from fixed convolution kernels \citep{dempster2021minirocket}. We use these feature sets as baselines. For the same eight causes studied here, \citet{betise2026} trained one-vs-rest classifiers on BeTiSe-generated series using TSFresh features, but evaluated performance over all series together rather than by the number of co-occurring causes.

Other supervised approaches learn detectors or representations from series. \citet{li2024automatic} trained a neural change-point detector on simulated data and compared it with the cumulative sum (CUSUM) test under several noise models. \citet{choi2026nonstationarity} evaluated pretrained time-series embeddings for a single mean shift, variance shift, or linear trend; summary statistics performed best for strong shifts, while some embeddings were competitive for weak shifts.

Classical diagnostics, which serve as a reference in our experiments, address these mechanisms through hypothesis tests. Unit-root tests \citep{dickey1979distribution} take a stochastic trend as the null hypothesis, stationarity tests take stationarity as the null \citep{choi2015almost}, and tests for autoregressive conditional heteroscedasticity (ARCH) target changes in conditional variance \citep{engle1982autoregressive}. Other procedures address structural breaks \citep{aue2013structural}, change points \citep{truong2020selective}, and anomalies \citep{chandola2009anomaly}. Studies of mean and variance changes include methods for mean change points \citep{wang2020univariate}, mean stationarity \citep{to2024mean}, joint mean and variance changes \citep{messer2022bivariate}, and gradual variance changes under a changing mean \citep{liang2021gradual}. These procedures address individual mechanisms or prespecified combinations.

Topological data analysis (TDA) offers another approach to feature construction by characterizing data across scales \citep{deywang2022computational,chazal2021introduction}. Its main tool, persistent homology, tracks the appearance and disappearance of connected components and loops. For time series, delay embeddings of sliding windows describe recurrence and periodicity \citep{perea2015sliding}, while sublevel filtrations describe the arrangement of series values; \citet{bois2026persistent} and \citet{ravishanker2021introduction} review these approaches. Applications include recurrence-plot analysis \citep{ichinomiya2025machine}, domain-informed features \citep{heo2024persistent}, and multivariate anomaly detection \citep{gharami2026tame}.

For classification, \citet{umeda2017time} used topological features as neural-network inputs, \citet{karan2021time} summarized persistence diagrams of delay-embedded subwindows, and \citet{guzel2023classification} classified stochastic processes using diagram summaries. Learned representations can also incorporate topological information \citep{kim2026topocl}. These studies establish ways to represent series topologically.

We examine the diagnostic value of these persistence summaries when several mechanisms act together. We ask how detection changes with the number of co-occurring mechanisms, whether topological features improve detection beyond statistical features after controlling for feature count and statistics of the same windows, and which mechanisms benefit. Section~\ref{sec:protocol-inference} states these questions as hypotheses in four groups, and six of
their contrasts are tested once more on an independently generated sample.

The contribution is an evaluation design and a feature set assembled from established summaries, rather than a new detector:
\begin{itemize}
  \item a multi-label task in which 36{,}000 simulated series in 72 classes are labeled with up to five of eight causes, one detector is trained per cause, and each detector is scored separately for each number of co-occurring causes (Sections~\ref{sec:data-task} and~\ref{sec:data}); the series, features, and code are public;
  \item TDA-90, a 90-dimensional set of persistence summaries of delay embeddings and sublevel filtrations, computed on windows and whole series (Section~\ref{sec:features});
  \item a controlled protocol for measuring what one feature family adds to another, with shared cross-validation folds, three controls (catch22 as an additional statistical feature set, a fixed feature count, and statistics of the same windows), corrected resampled tests, and confirmation on an independently generated sample (Section~\ref{sec:protocol}).
\end{itemize}

With four co-occurring causes, adding topological features to the TSFresh features improved
mean balanced accuracy under both classifiers. The gain exceeded that from catch22 and
persisted at a fixed feature count and after accounting for windowed level and roughness statistics. On an independently generated sample, the gain was
confirmed under logistic regression, whereas under gradient boosting only the gain for mean shifts
was confirmed. Volatility and mean shifts benefited most, and trends and point anomalies little or
not at all. As more causes co-occurred, accuracy fell less for topological features alone
than for TSFresh alone. Combining the two sets gave higher accuracy than either alone,
although identifying the exact set of causes remained difficult. On series
from another generator, from other volatility mechanisms, and with events away from the center,
the detectors kept high balanced accuracy for most causes, but a classical test detected variance
shifts more accurately.

Section~\ref{sec:method} defines the task and features, Section~\ref{sec:protocol} describes the experiments, Section~\ref{sec:results} presents the results, and Section~\ref{sec:discussion} discusses their interpretation and limits.
\section{Methodology}
\label{sec:method}

\subsection{Diagnosis framework}
\label{sec:data-task}
We consider eight departures from a stationary autoregressive moving-average (ARMA) process
with constant conditional variance: a stochastic trend (S), volatility (V), a linear trend
(T), a trend shift (R), a mean shift (M), a variance shift (Q), a point anomaly (P), and a
collective anomaly (C); Section~\ref{sec:data} describes how they are generated. Seven of them
make a series non-stationary: the stochastic trend, the trends, and the breaks change its
distribution over time, and the anomalies change it at the positions they affect. Volatility does not: under the parameter constraints of the generator (Appendix~\ref{app:generator}), a
stationary autoregressive (AR) or ARMA base remains stationary with innovations
from a generalized ARCH (GARCH) or exponential GARCH (EGARCH) model. Only the
conditional variance changes over time
\citep{bollerslev1986generalized,nelson1991conditional}; a series that combines volatility with another cause is non-stationary because of that other
cause. 

We keep overlapping mechanism labels mutually exclusive: a trend shift is a
linear trend whose direction reverses, so no class contains both T and R; a series with a trend
shift is labeled R and not T, even in combination with other causes (for example R and P), and
it counts as a negative for the T detector.

The number of causes present in a series is its
\emph{level}~$h$. Level~0, the base process without any cause, is called the stationary
class; a positive level does not imply non-stationarity, since a series whose only cause is
volatility is stationary.

\begin{figure}[t]
  \centering
  \begin{adjustbox}{max width=\textwidth}
  \begin{tikzpicture}[
      font=\footnotesize, >={Stealth[length=2.2mm]},
      box/.style={draw, rounded corners=2pt, align=center, inner sep=4pt, minimum height=11mm},
      det/.style={draw, rounded corners=1.5pt, text width=31mm, align=left, minimum height=4.6mm,
                  inner xsep=2pt, inner ysep=1pt, font=\scriptsize},
      fs/.style={draw, rounded corners=1.5pt, text width=27mm, align=center, minimum height=5mm,
                 inner xsep=1pt, inner ysep=1pt, font=\scriptsize},
      lab/.style={font=\scriptsize\itshape, text=black!70}]
    \definecolor{ctda}{HTML}{0072B2}\definecolor{ctsf}{HTML}{E69F00}\definecolor{cc22}{HTML}{009E73}

    \node[box, text width=20mm] (in) at (0, -6.5mm) {Series\\[1pt] standardized to $\mathbf{z}$};

    \node[fs, fill=ctda!15, draw=ctda, right=11mm of in, yshift=9mm]  (tda) {TDA (90)};
    \node[fs, fill=ctsf!18, draw=ctsf, below=1.2mm of tda]           (tsf) {TSFresh (771)};
    \node[fs, fill=cc22!15, draw=cc22, below=1.2mm of tsf]           (c22) {catch22};
    \node[fs, below=1.2mm of c22]                                     (cmb) {or a combined set};
    \node[draw, rounded corners=2pt, inner sep=3pt, fit=(tda)(tsf)(c22)(cmb)] (fe) {};
    \node[lab, above=0.5mm of fe] {feature engineering};

    \foreach \c/\n [count=\i] in {S/stochastic trend, V/volatility, T/linear trend, R/trend shift,
                                   M/mean shift, Q/variance shift, P/point anomaly, C/collective anomaly} {
      \node[det, anchor=north west] (d\i) at ($(fe.north east) + (12mm, 4.5mm - \i*5.6mm)$)
           {\textbf{\c}\; \n};
    }
    \node[draw, rounded corners=2pt, inner sep=3pt, fit=(d1)(d8)] (dets) {};
    \node[lab, above=0.5mm of dets] {eight binary detectors (LR or HGB)};

    \node[box, text width=27mm, right=20mm of dets] (rule)
         {Decision rule\\[2pt]{\scriptsize direct: $p_j(\mathbf{x}) > 0.5$}\\{\scriptsize constrained: eq.~\eqref{eq:decode}}};
    \node[box, text width=19mm, right=9mm of rule] (out) {Set of causes\\[1pt] e.g.\ $\{\mathrm{S}, \mathrm{V}, \mathrm{M}\}$};

    \draw[->, thick] (in.east) -- (in.east -| fe.west);
    \draw[->, thick] (fe.east) -- node[lab, above] {$\mathbf{x}$} (fe.east -| dets.west);
    \node[lab, below=0.5mm of fe.south] {feature vector $\mathbf{x}$};
    \draw[->, thick] (dets.east |- rule.west) -- node[lab, above] {$p_S, \dots, p_C$} (rule.west);
    \draw[->, thick] (rule) -- (out);

  \end{tikzpicture}
  \end{adjustbox}
  \caption{The diagnosis framework (Section~\ref{sec:data-task}).
  Numbers in parentheses after feature names give the feature counts. LR denotes logistic regression and
  HGB denotes histogram gradient boosting.}
  \label{fig:pipeline}
\end{figure}
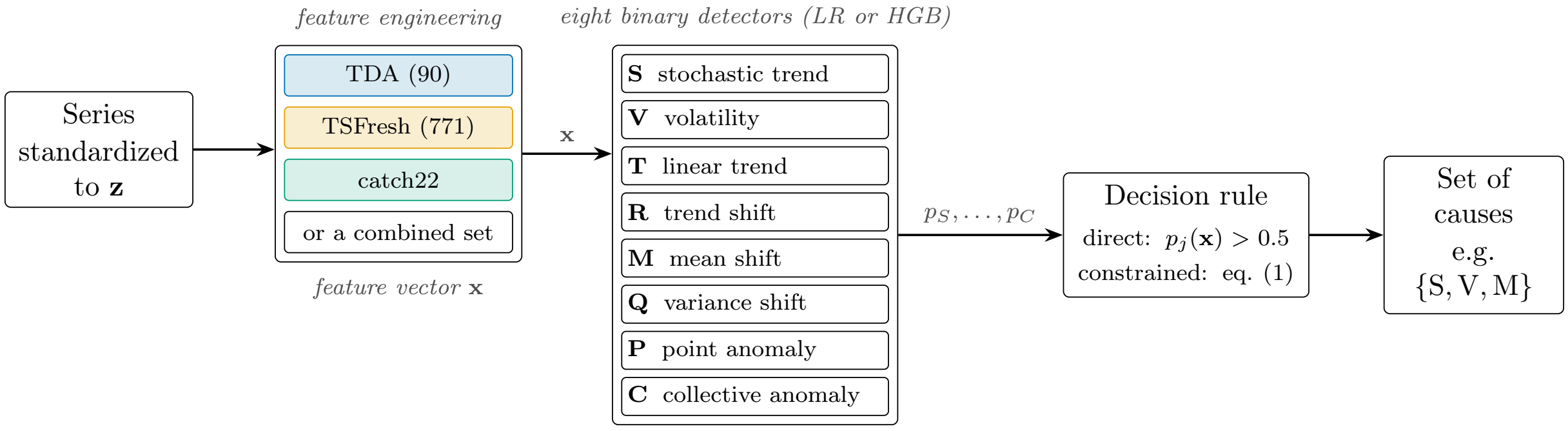

With the causes indexed by $j = 1, \dots, 8$ in the order S, V, T, R, M, Q, P, C of Fig.~\ref{fig:pipeline}, the label
vector of a series is $\mathbf{y} = (y_1, \dots, y_8) \in \{0, 1\}^8$, with $y_j = 1$ if cause
$j$ is among the causes of its class. Detector $j$ is a binary classifier that predicts $y_j$,
whatever other causes are present. Its decision is a detection, and the set of the eight
decisions is the diagnosis of the series.

A diagnosis takes three steps (Fig.~\ref{fig:pipeline}). The series is standardized to zero
mean and unit variance, removing its overall level and scale as class indicators; it is mapped to a feature vector $\mathbf{x}$
(Sections~\ref{sec:features} and~\ref{sec:features-baselines}); and the probabilities
$p_j(\mathbf{x})$ returned by the detectors are turned into a set of causes. The direct rule
reports cause $j$ whenever $p_j(\mathbf{x}) > 0.5$ and can therefore return combinations that the
design excludes, such as volatility with a variance shift or two breaks. The
constrained rule returns the admissible combination with the highest score,
\begin{equation}
  \begin{aligned}
  \hat{\mathbf{y}}(\mathbf{x}) = \operatorname*{arg\,max}_{\mathbf{y} \in \mathcal{Y}} \; \sum_{j=1}^{8}
  \bigl[\, & y_j \log p_j(\mathbf{x}) \\
  & + (1 - y_j) \log\bigl(1 - p_j(\mathbf{x})\bigr) \bigr],
  \end{aligned}
  \label{eq:decode}
\end{equation}
where $\mathcal{Y} \subset \{0, 1\}^8$ contains the label vectors of the 72 classes; the sum
would be the log-probability of $\mathbf{y}$ if the eight labels were conditionally independent given $\mathbf{x}$ and the
$p_j(\mathbf{x})$ calibrated probabilities. Conditional independence is not established, and the detector probabilities are only approximately calibrated (Section~\ref{sec:res-diagnosis}), so the
sum serves as a score under a conditional-independence approximation.
$\mathcal{Y}$ encodes the restrictions of the generator (Section~\ref{sec:data-levels}), so the
constrained rule applies only to series that obey them.

Each detector is trained once on the series of all levels, and the level is not an input. The
level enters only the evaluation, in which each detector is scored on the series of each level
separately (Section~\ref{sec:protocol}); at level~$h$ a detector must therefore recognize its
cause in the presence of up to $h-1$ other causes. All feature sets are computed from the
standardized series $\mathbf{z} \in \mathbb{R}^n$ ($n = 500$ in the experiments).

\subsection{Topological features}
\label{sec:features}

We construct TDA-90 from 90 summaries of persistence diagrams, using the two filtrations defined below.

\subsubsection{Topological preliminaries}
\label{sec:bg}
\label{sec:background}
Persistent homology takes a \emph{filtration}, a nested family of simplicial complexes
$K_r \subseteq K_s$ for $r \le s$, and records for each connected component ($H_0$) or loop
($H_1$) the scale $b$ at which it appears and the scale $d$ at which it disappears
\citep{edelsbrunner2010computational}; \citet{chazal2021introduction} and
\citet{hensel2021survey} survey its use in data analysis and machine learning. These pairs
$(b, d)$ form the \emph{persistence diagram}; $\ell = d - b$ is the lifetime of a pair, and a
class that never disappears is \emph{essential}.

\begin{figure}[t]
  \centering
  \includegraphics[width=\textwidth]{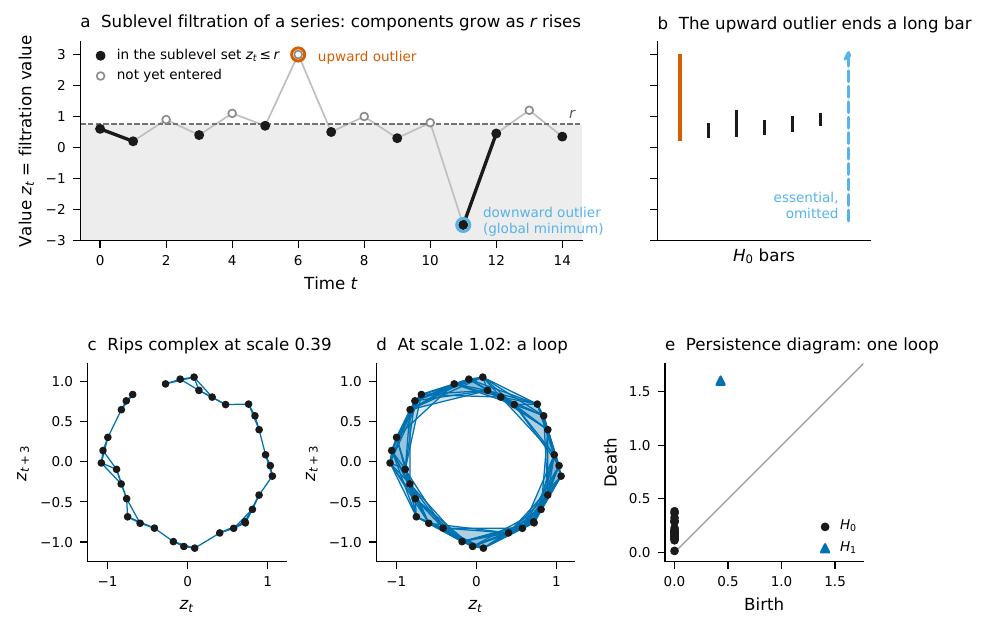}
  \caption{The two filtrations of TDA-90 on toy data. (a)~A series of 15 values with an upward
  outlier at $t = 6$ and a downward outlier at the global minimum, $t = 11$; the sublevel set at
  level $r$ (shaded) consists of the filled points and the edges between consecutive ones.
  (b)~The $H_0$ barcode of the sublevel filtration, on the vertical scale of (a): the upward
  outlier ends the longest finite bar, whereas the downward outlier starts the essential class,
  which is omitted; lowering it further changes no finite bar. (c,~d)~The delay embedding of a
  sinusoid with a small periodic perturbation (36 values) and its Vietoris--Rips complex at two
  scales; at the larger scale the edges close a loop, which is a class of $H_1$. For drawing,
  the embedding has dimension~2 and delay~3; TDA-90 uses dimension~3 and delay~1. (e)~The
  persistence diagram of the point cloud of (c,~d); the loop is the $H_1$ point far from the
  diagonal.}
  \label{fig:prelim}
\end{figure}

TDA-90 builds filtrations from a time series in two ways. The delay embedding
\citep{takens1981detecting} turns the series into a point cloud with embedding dimension $E$ and time delay $\tau$.
Each point is a vector $(z_t, z_{t+\tau}, \dots, z_{t+(E-1)\tau}) \in \mathbb{R}^E$.
On sliding windows, the
Vietoris--Rips filtration of these points describes the geometry of the trajectory
\citep{perea2015sliding}. The sublevel filtration filters the time axis by the sets
$\{t : z_t \le r\}$. Two properties of these filtrations are used below: sublevel $H_0$
persistence responds differently to upward and downward outliers, and Rips persistence scales
with the amplitude of a window (Fig.~\ref{fig:prelim}).

\label{sec:background-sublevel}
Let $\mathbf{z} = (z_0, \dots, z_{m-1})$, with distinct values, be a function on the path
graph with vertices $\{0, \dots, m-1\}$ and edges $\{t, t+1\}$. In the sublevel filtration,
vertex $t$ enters at $z_t$ and edge $\{t, t+1\}$ at $\max(z_t, z_{t+1})$; each local minimum
starts a component, and when two components meet, the one with the larger minimum ends (the
elder rule). The path graph has no cycles, so only $H_0$ is non-trivial; the essential class
of the global minimum is omitted. An upward outlier
$z_t > \max(z_{t-1}, z_{t+1})$, $0 < t < m-1$, ends a finite bar at $z_t$ with lifetime at
least $z_t - \max(z_{t-1}, z_{t+1})$, since the two components it joins have minima no larger
than $z_{t-1}$ and $z_{t+1}$. A downward outlier that is the global minimum has no such effect: once $z_t$ is the global
minimum, lowering it further changes neither the order of the simplices nor the value of any
simplex other than vertex~$t$, and hence no finite bar. Fig.~\ref{fig:prelim}a,b illustrates both cases. The superlevel filtration,
the sublevel filtration of $-\mathbf{z}$, exchanges the two cases; TDA-90 does not use it.

\label{sec:background-rips}
A window $z_a, \dots, z_{a+w-1}$ becomes the point cloud
\begin{equation}
  X = \{(z_t, z_{t+\tau}, \dots, z_{t+(E-1)\tau}) : a \le t \le a+w-1-(E-1)\tau\} \subset \mathbb{R}^E ,
  \label{eq:embedding}
\end{equation}
of $w - (E-1)\tau$ points.
In the Vietoris--Rips filtration of a finite $X \subset \mathbb{R}^E$, a subset of $X$
enters as a simplex at the value of its diameter; $\mathrm{Dgm}_k(X)$ denotes the diagram in
dimension $k$. Every point is a component at scale~0, so every bar of $\mathrm{Dgm}_0(X)$ is
born at~0, and its deaths are the edge lengths of a minimum spanning tree of $X$. It follows
directly from this definition that scaling the point cloud by $c > 0$ multiplies every birth and
death by $c$, $\mathrm{Dgm}_k(cX) = c\,\mathrm{Dgm}_k(X)$. This elementary property has one consequence
used below: every summary of the windowed Rips blocks (B1--B3) of Section~\ref{sec:features-tda}
other than the persistent entropy changes with the amplitude of a window, whereas the entropy
depends only on the ratios $\ell_i / \sum_j \ell_j$. Because each series is standardized as a
whole, differences in amplitude between its windows are preserved in the windowed summaries.

\subsubsection{The TDA-90 features}
\label{sec:features-tda}
\begin{figure}[t]
  \centering
  \includegraphics[width=\textwidth]{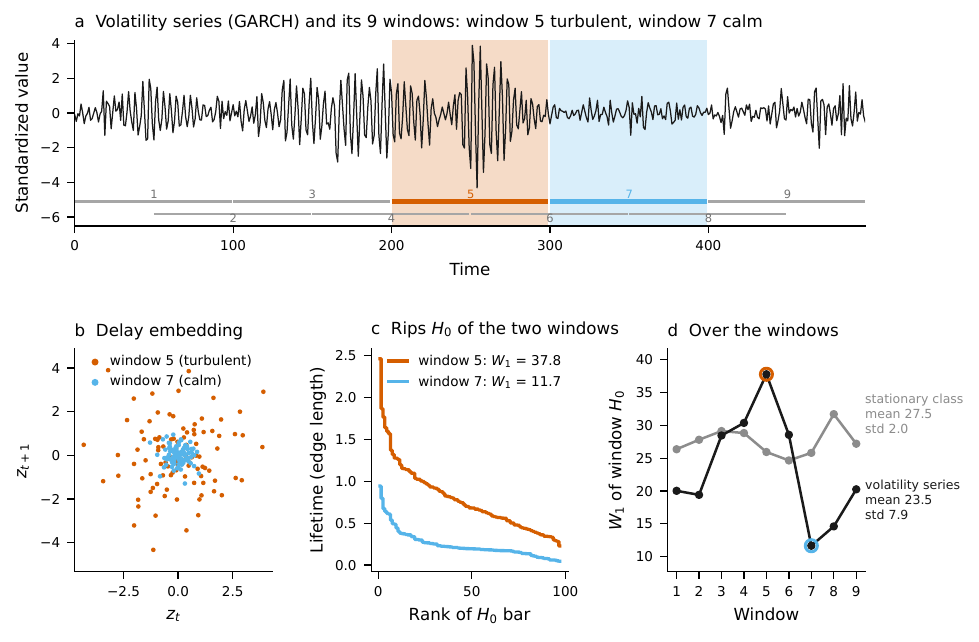}
  \caption{Construction of the windowed Rips block of TDA-90, and what it measures. (a)~A volatility series (GARCH innovations) from the seed-42 sample, standardized and cut into nine windows of
  100 points with 50\,\% overlap; window~5 is turbulent and window~7 calm. (b)~The delay
  embedding (dimension~3, delay~1) of the two windows, projected on its first two
  coordinates. (c)~The lifetimes of the Rips $H_0$ bars of the two windows, which are the
  edge lengths of a minimum spanning tree, in decreasing order; the 1-Wasserstein distance
  $W_1$ to the empty diagram is half their sum. (d)~$W_1$ in each window, for the volatility series and for a series of the stationary class; TDA-90 keeps its mean and standard deviation over windows.
  The Rips $H_1$ diagrams and the sublevel persistence features are not shown. The two series are illustrative: the volatility series has a large and the stationary-class
  series a median standard deviation of $W_1$ over windows within its class.}
  \label{fig:tda90}
\end{figure}

TDA-90 combines the two filtrations of Section~\ref{sec:background} in five blocks: three from the Rips persistence of overlapping windows of the series (B1--B3), one from the sublevel persistence of the same windows (B4), and one from the sublevel persistence of the whole series (B5) (Table~\ref{tab:tda90}, Fig.~\ref{fig:tda90}). Every summary is a function of a persistence diagram $D = \{(b_i, d_i)\}$ with lifetimes $\ell_i = d_i - b_i$; bars of infinite length are discarded. The windowed blocks use nine windows of width $w = \lfloor n/5 \rfloor = 100$ and step $w/2$, that is, with 50\,\% overlap.

\begin{table}[!htb]
\centering
\footnotesize
\caption{The five blocks of TDA-90. $W_1$ and the bottleneck distance are taken to the empty
diagram; $f_1$--$f_4$ are the coordinates of~\eqref{eq:carlsson}, $f_5 = \max_i \ell_i$; the landscape
norms use the persistence landscape. SD: standard deviation.}
\label{tab:tda90}
\setlength{\tabcolsep}{4pt}
\begin{tabular}{c >{\raggedright\arraybackslash}p{0.22\textwidth} >{\raggedright\arraybackslash}p{0.36\textwidth} >{\raggedright\arraybackslash}p{0.17\textwidth} r}
\toprule
Block & Filtration and input & Summaries of each diagram & Aggregation & Features \\
\midrule
{}B1 & Vietoris--Rips of the delay embedding of each of nine windows; $H_0$ &
$W_1$, bottleneck distance, $f_2$, $f_4$, $L^1$ norm of the first landscape (5) &
mean and SD over windows & 10 \\
B2 & as B1 &
persistent entropy (1) &
mean and SD over windows & 2 \\
B3 & as B1, $H_1$ &
$W_1$, bottleneck distance, $f_1$--$f_4$, persistent entropy, $L^1$ norm of the first landscape (8) &
mean and SD over windows & 16 \\
B4 & sublevel, $H_0$, each of nine windows &
number of bars; total, mean, SD, skewness, and 0.9-quantile of the lifetimes; second largest lifetime and its ratio to the largest; $f_1$ (9) &
mean, SD, range, and largest absolute change between consecutive windows & 36 \\
B5 & sublevel, $H_0$, whole series &
$f_1$--$f_5$; persistent entropy; $\lVert\cdot\rVert_1$ and $\lVert\cdot\rVert_2$ norms of the mean of the first five landscapes; the eight statistics of B4 other than $f_1$; Betti curve at ten points (26) &
none & 26 \\
\bottomrule
\end{tabular}
\end{table}

We fixed the embedding dimension at $E = 3$ and the delay at $\tau = 1$. The delay embedding \citep{takens1981detecting,perea2015sliding} then maps each window to the point cloud~\eqref{eq:embedding} of $w - 2$ points, whose Vietoris--Rips persistence in dimensions 0 and 1 is computed with Ripser \citep{bauer2021ripser,tralie2018ripser}. For each diagram, we compute two distances to the empty diagram.
The 1-Wasserstein distance is $W_1 = \tfrac12 \sum_i \ell_i$, and the bottleneck
distance is $\tfrac12 \max_i \ell_i$. We also compute the coordinates
\begin{equation}
  \begin{aligned}
  f_1 &= \sum_i b_i \ell_i, & f_2 &= \sum_i (d_{\max} - d_i)\, \ell_i,\\
  f_3 &= \sum_i b_i^2 \ell_i^4, & f_4 &= \sum_i (d_{\max} - d_i)^2 \ell_i^4,
  \end{aligned}
  \label{eq:carlsson}
\end{equation}
where $d_{\max} = \max_i d_i$ \citep{adcock2016ring}. We compute persistent
entropy as $-\sum_i (\ell_i/L) \log(\ell_i/L)$, with $L = \sum_i \ell_i$
\citep{chintakunta2015entropy}. We approximate the $L^1$ norm of the first persistence
landscape \citep{bubenik2015statistical} by the trapezoidal rule on 256 equally
spaced points of $[\min_i b_i, \max_i d_i]$.

Since every Rips $H_0$ bar is born at~0, $f_1$ and $f_3$ vanish in this
dimension and we omit them. The Betti curve counts the bars alive at each scale.
We omit its $L^1$ norm, used by \citet{guzel2023classification}, because it equals
$2 W_1$ for every diagram.

For each of the six remaining $H_0$ summaries and eight $H_1$ summaries, we
compute the mean and standard deviation across the nine windows. This yields 28
features in three blocks (Table~\ref{tab:tda90}). B1 groups the amplitude-sensitive
$H_0$ summaries, B2 isolates $H_0$ entropy, and B3 summarizes loops ($H_1$).
Only the means and standard deviations of the two entropies are insensitive to
the amplitude of the windows (Section~\ref{sec:background-rips}).

Block B4 computes in each window the sublevel diagram of $\mathbf{z}$ on the path graph $\{0, \dots, w-1\}$, by union--find with the elder rule and without the essential class, and summarizes it by the nine statistics of Table~\ref{tab:tda90}. By Section~\ref{sec:background-sublevel}, this block responds differently to upward and downward outliers.

Block B5 describes the sublevel diagram of the entire series $\mathbf{z}$.
Table~\ref{tab:tda90} lists its 26 features, including $f_5 = \max_i \ell_i$.
We evaluate the mean of the first five persistence landscapes at 100 equally spaced
points of $[\min_i b_i, \max_i d_i]$. From the resulting vector $\mathbf{v}$ we
compute $\lVert \mathbf{v} \rVert_1$ and $\lVert \mathbf{v} \rVert_2$ without
weighting the sums by the grid spacing. We evaluate the Betti curve at ten equally
spaced points of the same interval.

The 90 features are stored on their own scale, and undefined values are set to~0; logistic regression applies the signed-log transform to them, as to every other set (Section~\ref{sec:protocol-classifiers}). Appendix~\ref{app:cost} gives the extraction time.

\subsection{Baselines and combined sets}
\label{sec:features-baselines}

We extract features from each standardized series using the EfficientFCParameters
configuration of TSFresh~0.21.2 \citep{christ2018time}. We exclude unit-root and
stationarity tests, including the augmented Dickey--Fuller test, because they address
the detection target directly. We also exclude the coefficient of variation and a
query-similarity count. When these features are undefined, TSFresh would fill them
using statistics from other series. We omit the phase of the zero-frequency Fourier
coefficient because it is sensitive to scale. At $n = 500$, this leaves 771 features
(TSFresh-771), each computed from its own series alone.

We use aeon~1.6.0 \citep{middlehurst2024aeon} for both catch22 and MiniRocket.
The catch22 set contains the 22 features of \citet{lubba2019catch22}. We use MiniRocket
\citep{dempster2021minirocket} with its default configuration of about 10{,}000 features
and its ridge classifier (Section~\ref{sec:protocol-classifiers}). Its kernels are fixed,
but its biases depend on the training data, so we fit the transform within each training fold.

\label{sec:features-combined}
We concatenate TSFresh-771 with TDA-90 (861 features) to measure the incremental value of the topological features. We also concatenate TSFresh-771 with catch22 (793 features) to compare the gain from TDA-90 with that from another statistical feature set (Section~\ref{sec:protocol-plan}). To control feature count, we select 100 features either from TSFresh-771 alone or from its union with TDA-90 (Section~\ref{sec:protocol-budget}).

To assess whether statistics of the same windows account for the gain, we construct
a set of 24 windowed statistics (WS-24). In each of the nine TDA-90 windows, we compute six statistics of $\mathbf{z}$: the mean, standard deviation, median absolute deviation from the median, interquartile range, lag-1 autocorrelation, and range. We summarize each statistic across windows by its mean, standard deviation, range, and largest absolute change between consecutive windows, giving 24 features.

To measure local roughness, we compute six additional statistics in each of the same
nine windows. For the first differences $z_t - z_{t-1}$ within each window, we calculate
the standard deviation, median absolute deviation from the median, interquartile range,
and range. We also fit a first-order autoregression with an intercept to each window
by least squares. We compute the standard deviation and median absolute deviation
of the residuals. These measures help distinguish
local variability from trends and shifts in level within a window. Applying the same four
summaries across windows gives 24 additional features, extending WS-24 to WS-48.

We evaluate each set of windowed statistics alone and in combination with TSFresh.
We then assess what topological features add to each combination. For the block ablation
(Section~\ref{sec:res-ablation}), we use TSFresh and WS-24 as the baseline.
We add each topological block separately to this baseline. We then remove one block
at a time from the model that includes the baseline and all five blocks.
\section{Experimental design}
\label{sec:protocol}
\subsection{Synthetic data}
\label{sec:data}
\label{sec:data-causes}

The main, replication and controlled event-position samples were generated with BeTiSe~0.6.0 \citep{betise2026} (Appendix~\ref{app:generator}); point
anomalies use its spike mode, and the other causes its default settings. Each series starts with a stationary AR or ARMA process.
Two causes modify this process directly. A \emph{stochastic trend} (S) replaces it
with a random walk or an integrated autoregressive (ARI) process. For \emph{volatility}
(V), we replace the innovations with GARCH or EGARCH innovations.

We apply the other six causes as overlays in a fixed order, with trends and shifts
preceding anomalies. A \emph{linear trend} (T) has a direction drawn per series.
A \emph{trend shift} (R) reverses that direction once. A \emph{mean shift} (M) or
\emph{variance shift} (Q) introduces one break in a random direction. A \emph{point
anomaly} (P) replaces one value with a spike above or below the mean. A \emph{collective
anomaly} (C) offsets a short stretch of the series.

Breaks and anomalies occur between 0.4 and 0.6 of the series length
(see Section~\ref{sec:res-position} for other positions). The spike magnitude is
1.1 to 2.6 times the largest absolute deviation from the mean after applying trends
and shifts. The spike thus gives the largest deviation by construction, and its size
increases with the spread introduced by other causes.

\label{sec:data-levels}
The 72 classes comprise the stationary class and the combinations in BeTiSe's
canonical composition file. Each combination contains at most one structural break
(a shift in trend, mean or variance) and at most one anomaly. To avoid confounding the two variance
mechanisms, BeTiSe never combines volatility with a variance shift.

Table~\ref{tab:levels} gives the class distribution across levels 0 to 5.
Both level-5 classes combine a stochastic trend, volatility, a linear trend and a
mean shift with either a point or a collective anomaly. Only the anomaly detectors
have both positive and negative examples at level~5. Level~4 is therefore the highest
level at which all eight detectors can be evaluated. As the share of positive series
for each detector varies across levels, the design cannot separate the effects of
the number of causes and their composition on accuracy.

\begin{table}[t]
\centering
\small
\caption{Classes and series per level, and positive series per detector at each level, in every sample. Level = number of causes; 500 series per class. The share of positive series of a detector changes from level to level (for instance, at level~4 S is present in 5\,500 of 6\,500 series and R and Q in 1\,000 each), so a change of accuracy across levels reflects both the number of co-occurring causes and the composition of the level. S stochastic trend, V volatility, T linear trend, R trend shift, M mean shift, Q variance shift, P point anomaly, C collective anomaly.}
\label{tab:levels}
\begin{tabular}{l rr rrrrrrrr}
\toprule
& & & \multicolumn{8}{c}{Positive series per detector} \\ \cmidrule(l){4-11}
Level & Classes & Series & S & V & T & R & M & Q & P & C \\
\midrule
0 & 1 & 500 & 0 & 0 & 0 & 0 & 0 & 0 & 0 & 0 \\
1 & 8 & 4\,000 & 500 & 500 & 500 & 500 & 500 & 500 & 500 & 500 \\
2 & 22 & 11\,000 & 3\,500 & 3\,000 & 3\,000 & 2\,000 & 2\,500 & 2\,000 & 3\,000 & 3\,000 \\
3 & 26 & 13\,000 & 7\,500 & 6\,000 & 6\,000 & 2\,500 & 4\,500 & 2\,500 & 5\,000 & 5\,000 \\
4 & 13 & 6\,500 & 5\,500 & 4\,500 & 4\,500 & 1\,000 & 3\,500 & 1\,000 & 3\,000 & 3\,000 \\
5 & 2 & 1\,000 & 1\,000 & 1\,000 & 1\,000 & 0 & 1\,000 & 0 & 500 & 500 \\
\midrule
All & 72 & 36\,000 & 18\,000 & 15\,000 & 15\,000 & 6\,000 & 12\,000 & 6\,000 & 12\,000 & 12\,000 \\
\bottomrule
\end{tabular}
\end{table}

\label{sec:data-sample}
A sample contains 500 series of length 500 per class (36{,}000 series). Within a class, the series are
divided equally over the variants of the base process (AR and ARMA or, in classes with S,
random walk and ARI) and, in classes with V, over the four combinations of base and
volatility model. Each scenario has a distinct seed derived from the sample's master seed,
the class name and the zero-based index of the scenario within that class.
We use three samples that differ only in the master seed. The \emph{main sample} (seed 2027)
gives every table and figure unless stated otherwise. The sample with seed~42 gives a second
estimate of every hypothesis (Table~\ref{tab:hypotheses}), the comparison with classical tests,
and the detectors that are applied to series from other generators and with other event
positions (Section~\ref{sec:res-xgen}). The sample with seed~726041 provides the independent replication
(Section~\ref{sec:inference}).

\subsection{Classifiers, folds, and metrics}
\label{sec:protocol-classifiers}

We use logistic regression (LR) and histogram gradient boosting (HGB) from
scikit-learn~1.9.1 \citep{pedregosa2011scikit} for all feature sets
(Section~\ref{sec:features-combined}) except MiniRocket.

For LR, we apply the signed-log transform $\operatorname{sign}(v)\log(1+|v|)$ once to each input before
standardization. For each detector and training fold, we choose the inverse strength
$C$ of the $L^2$ penalty from ten logarithmically spaced values between $10^{-3}$
and $10^{3}$. We minimize log-loss using threefold cross-validation within the
training fold, stratified by class. Newton's method (tolerance $10^{-8}$) gave no
convergence warnings.

HGB uses balanced class weights, seed~42 and otherwise default settings.
For MiniRocket, we scale the features and select the penalty of its class-weighted
ridge classifier by internal cross-validation over ten values from $10^{-3}$ to $10^{3}$.
Only $C$ and the ridge penalty are tuned. All other settings are fixed across
detectors and feature sets.

\label{sec:protocol-cv}
Within each sample, the internal comparisons use one 5-fold cross-validation, stratified by class with seed~42 and
shared by every feature set, classifier, and analysis, so that all comparisons are paired by
fold. Each fold holds 100 series of every class, so in each fold a detector is trained on
28{,}800 series and tested on 7{,}200. The multi-label problem is decomposed into eight binary
problems, one per cause \citep{zhang2014review}: the positive series of detector~$j$ are those
whose class contains cause~$j$, whatever other causes it contains, and its negative series are
all others, including the stationary class. The share of positive series therefore differs
between detectors, from one sixth for R and Q to one half for S (Table~\ref{tab:levels}), and
every classifier is class-weighted to give the two classes of each detector equal total weight.
Input standardization, the choice of $C$, the MiniRocket transform, ridge-penalty selection,
and the feature selection described below are fitted on the training folds only. Feature
extraction uses no labels and acts on each series separately.
TSFresh-771 contains no feature that TSFresh fills with statistics of other series, and it
has no missing values in any sample, so no imputation is needed. A sensitivity analysis on an earlier
simulation sample examined the separate effects of batch imputation and the zero-frequency
Fourier phase feature. Under gradient boosting, training-fold imputation increased the $p$ value
for H1 from 0.041 to 0.129. Excluding the phase feature had no further effect. Removing both
imputed features, with or without the phase feature, yielded a $p$ value of 0.156.

Each detector is scored on the test-fold series of each level (Section~\ref{sec:data-task}) by
two measures that do not depend on the share of positive series. The
primary measure is balanced accuracy, the mean of the true-positive and the true-negative rate
at the classifier's own threshold (probability~0.5, or~0 for the ridge decision value). The
second is the area under the receiver operating characteristic curve (AUC), the probability
that a randomly drawn held-out positive series receives a higher score than a negative one,
with ties counted as one half. A detector is scored at a level only if both of its classes occur there, so level~0
contributes no per-level balanced accuracy or AUC and at level~5 only the P and C detectors are scored (Section~\ref{sec:data}). The summary of a feature
set at a level is the mean over the eight detectors within each fold, and its \emph{drop} is
its mean at level~4 minus its mean at level~1, which is negative when accuracy is lost. A
positive difference between the drops of two sets therefore means that the first set loses
less.

\label{sec:protocol-budget}
To hold feature count fixed, we select 100 features per detector from each pool.
Within each training fold, before the inner search for $C$, we rank the 861 features
of TSFresh-771 and TDA-90 by mutual information with the detector's label.
We use the nearest-neighbor estimator in scikit-learn \citep{ross2014mutual}
with seed~42.

For ranking only, we apply the signed-log transform to the topological features
in a separate copy. The classifier receives the selected columns in their original form, so LR applies the
transform once. From the same ranking, we take the 100 highest-ranked TSFresh
features (\emph{TSFresh top-100}) or the 100 highest-ranked features overall
(\emph{union top-100}). The accuracy difference measures the benefit of allowing
topological features into the selection.

\subsection{Inference and hypotheses}
\label{sec:protocol-inference}

\label{sec:protocol-plan}
The four groups below organize the analyses on the main and seed-42 samples.
H1, H5, and H9 are the focal comparisons in the first three groups. Group~4 has one
focal comparison per window control (H12 and H12$'$). Table~\ref{tab:hypotheses}
summarizes the eight-detector means. Only the primary family specified separately
for the independent replication below is confirmatory.
\begin{enumerate}
  \item \emph{Feature sets alone} (H1--H4). We hypothesized that TDA-90 loses less accuracy than
  TSFresh-771 from one to four causes (H1). We also compare the two sets with four causes (H2, with no significant difference expected); TDA-90 is compared with catch22 and MiniRocket without an
  expected direction (H3); and, with four causes, TDA-90 is ahead for volatility and mean shifts
  and TSFresh-771 for point anomalies (H4).
  \item \emph{TDA-90 added to TSFresh-771} (H5--H8). We hypothesized that adding TDA-90 raises accuracy
  with four causes (H5). Further, the gain grows from one to four causes (H6), exceeds the gain
  from adding catch22 (H7), and is positive for the volatility detector (H8).
  \item \emph{Equal budget} (H9--H11). We hypothesized that with four causes, union top-100 is more
  accurate than TSFresh top-100 (H9). Further, the difference grows from one to four causes
  (H10), and the volatility detector selects the largest share of TDA-90 features (H11).
  \item \emph{Windowed statistical controls} (H12--H15, H12$'$--H15$'$). We hypothesized that with four causes, adding TDA-90
  to TSFresh-771 + WS-24 raises accuracy (H12). Further, with four causes TSFresh-771 + TDA-90 is
  more accurate than TSFresh-771 + WS-24 (H13); TDA-90 and WS-24 alone are compared without an
  expected direction (H14), as is the gain of H12 for each detector (H15). H12$'$--H15$'$
  repeat these four comparisons with WS-48, which adds local-roughness statistics to WS-24
  (Section~\ref{sec:features-combined}).
\end{enumerate}

\label{sec:inference}
The main and seed-42 samples provide exploratory evidence. Some hypotheses were formulated
after examining earlier simulation results. In each sample, the 24{,}000 series without
point anomalies also occur in an earlier development sample.
Before the sample with seed~726041 was generated, we fixed in a written analysis plan
six contrasts at level~4 in balanced accuracy, each under both classifiers: C1 = H5, C2 = H9,
C3 = H12$'$, C4 = H13$'$, and the gain of C1 for the volatility (C5) and mean-shift (C6)
detectors. An overlap check found no matching series in earlier samples at an absolute tolerance
of $10^{-12}$. We fitted and evaluated the models within this new sample using the same
fivefold protocol. We applied Holm's procedure \citep{holm1979simple} to the twelve
primary tests together and separately to the four secondary WS-24 tests (H12 and H13
under both classifiers). A planned sensitivity check applied Holm to all sixteen tests.
We report other replication summaries descriptively.

Each comparison is the difference in score between two feature sets under the same
classifier, computed in each fold. The five fold differences
$\delta_1, \dots, \delta_5$, with sample mean $\bar\delta$ and sample variance $s^2$, are not
independent, because the training sets of the folds overlap; they are therefore tested with the corrected resampled $t$-test of \citet{nadeau2003inference},
\begin{equation}
  t = \frac{\bar\delta}{\sqrt{\left(\frac{1}{5} + \frac{n_{\mathrm{test}}}{n_{\mathrm{train}}}\right) s^2}},
  \qquad \frac{n_{\mathrm{test}}}{n_{\mathrm{train}}} = \frac14,
  \label{eq:nb}
\end{equation}
against a $t$ distribution with 4 degrees of freedom, two-sided. The denominator of~\eqref{eq:nb} is the corrected standard error. A
comparison of drops uses the fold-wise difference of drops. For the main and seed-42 samples, we report unadjusted, exploratory $p$ values
unless specified otherwise. The per-detector differences of Fig.~\ref{fig:per-cause} (H4, H8, H15, and the
equal-budget difference for each detector) are also reported with Holm adjustment over their 32
tests under each classifier. For H2, we also report the 95\,\% interval, the mean difference plus or minus $t_{4,\,0.975}$ times its corrected standard error. We use this interval to describe the range of differences compatible with the data; a non-significant test does not establish equivalence.

\subsection{Software and computation}
\label{sec:protocol-software}
\begin{sloppypar}
The analyses use Python~3.11.16 with BeTiSe~0.6.0, scikit-learn~1.9.1, NumPy~2.3.5,
pandas~3.0.6, SciPy~1.17.1, TSFresh~0.21.2, Ripser~0.6.15, aeon~1.6.0, and statsmodels~0.15.0.
They ran on a university high-performance computing cluster; for the main sample,
features were extracted on AMD EPYC 7763 nodes and the detectors were fitted mainly on AMD EPYC
7H12 nodes, with the wall times given in Appendix~\ref{app:cost}. The code archive includes
scripts for reconstructing the numerical tables and plots from the saved outputs.
\end{sloppypar}
\section{Results}
\label{sec:results}

Unless indicated otherwise, we report balanced accuracy on the main sample.
Table~\ref{tab:hypotheses} summarizes the aggregate comparisons for the main and seed-42
samples. Appendix~\ref{app:full} reports additional estimates, standard errors and AUC results. In this section, TSFresh and the topological features
denote TSFresh-771 and TDA-90, respectively. We call their union the combined set.

\subsection{Feature sets alone, across levels}
\label{sec:res-levels}

\begin{figure}[t]
  \centering
  \includegraphics[width=\textwidth]{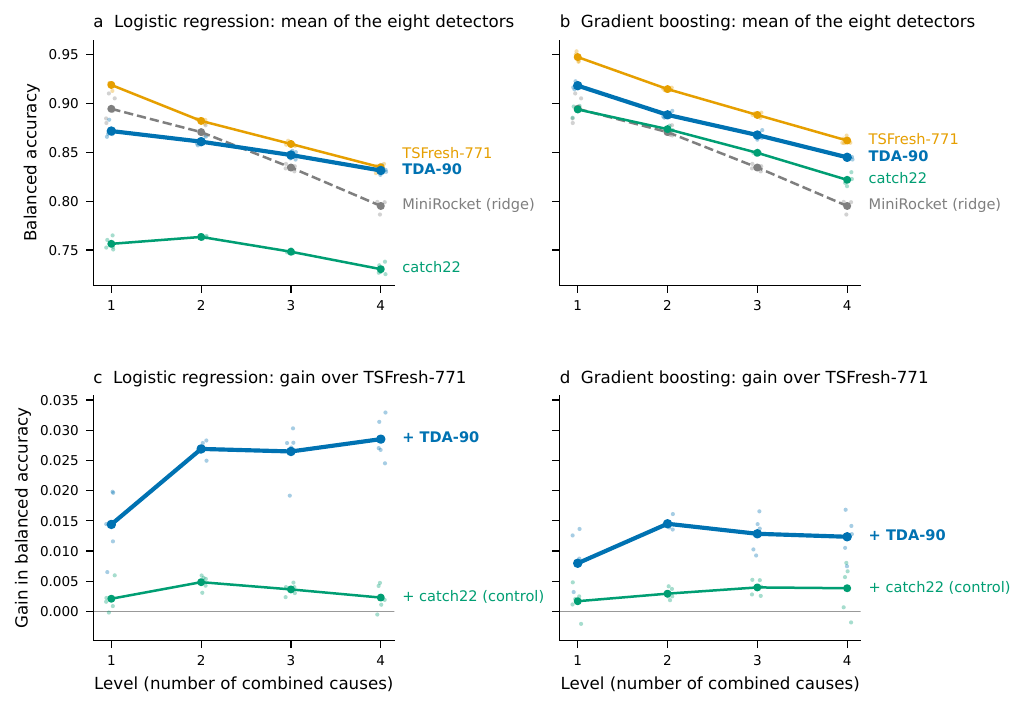}
  \caption{Mean balanced accuracy of the eight detectors at each level (a, b), and gain over
  TSFresh-771 from adding TDA-90 or the catch22 control (c, d), under logistic regression
  (a, c) and gradient boosting (b, d), main sample. Lines join the means over the five folds; small points
  are the fold values. MiniRocket, with its ridge classifier, is the same in a and b. Level~5
  is omitted because only two of its detectors are scored (Section~\ref{sec:protocol-cv}).
  For individual sets see Table~\ref{tab:levels-full}, for gains at levels~1 and~4 see Table~\ref{tab:complement}, and for tests see Table~\ref{tab:hypotheses}.}
  \label{fig:levels}
\end{figure}

With a single cause, TSFresh was the most accurate individual feature set under both
classifiers (Table~\ref{tab:levels-full}). All sets lost accuracy as causes combined, which
reflects both the number of causes and the composition of each level
(Section~\ref{sec:data-levels}). The topological features lost less accuracy than TSFresh (Fig.~\ref{fig:levels}a,b): the difference between their
drops from one to four causes was $+0.044$ under logistic regression ($p<0.001$) and $+0.012$
under gradient boosting ($p=0.023$); the AUC difference was significant under logistic
regression only. With four causes, the two sets showed no significant difference under logistic
regression ($-0.003$; 95\,\% interval $[-0.009, 0.003]$), whereas TSFresh was more accurate
under gradient boosting ($-0.017$, $p<0.001$). With four causes, TDA-90 was more accurate than
catch22 and MiniRocket under both classifiers; its drop showed no significant difference from
that of catch22 and was smaller than that of MiniRocket under logistic regression only
(Table~\ref{tab:hypotheses}).

The smaller drop for the topological features may partly reflect their lower initial
accuracy. Section~\ref{sec:res-complement} therefore compares TSFresh with and without
these features at the same level.

\subsection{Incremental contribution of topological features}
\label{sec:res-complement}

\begin{table}[t]
\centering
\footnotesize
\setlength{\tabcolsep}{4pt}
\caption{Gains in mean balanced accuracy over TSFresh with one (L1) and four (L4) causes.
H7 compares the two additions. At a fixed budget of 100 features per detector, H9 compares
selection from the union with selection from TSFresh alone. H6 and H10 test the change in gain.
Parentheses give corrected standard errors (Nadeau--Bengio test, five folds). $^{*}p<0.05$, $^{**}p<0.01$. See Fig.~\ref{fig:levels}c,d for trends and Tables~\ref{tab:complement-full}
and~\ref{tab:budget-full} for detector and budget results.}
\label{tab:complement}
\begin{adjustbox}{max width=\textwidth}
\begin{tabular}{@{}llccc@{}}
\toprule
Classifier & Contrast & L1 & L4 & L4 $-$ L1 \\
\midrule
LR & Add TDA (H5, H6) & +0.014 (0.004)$^{*}$ & +0.029 (0.002)$^{**}$ & +0.014 (0.005)$^{*}$ \\
 & Add catch22 & +0.002 (0.002) & +0.002 (0.001) & 0.000 (0.001) \\
 & TDA vs. catch22 (H7) & +0.012 (0.003)$^{*}$ & +0.026 (0.001)$^{**}$ & --- \\
 & Top 100 (H9, H10) & +0.023 (0.003)$^{**}$ & +0.024 (0.002)$^{**}$ & +0.001 (0.003) \\
\midrule
HGB & Add TDA (H5, H6) & +0.008 (0.004) & +0.012 (0.002)$^{**}$ & +0.004 (0.004) \\
 & Add catch22 & +0.002 (0.002) & +0.004 (0.003) & +0.002 (0.004) \\
 & TDA vs. catch22 (H7) & +0.006 (0.002) & +0.009 (0.001)$^{**}$ & --- \\
 & Top 100 (H9, H10) & +0.007 (0.002)$^{*}$ & +0.012 (0.002)$^{**}$ & +0.005 (0.002) \\
\bottomrule
\end{tabular}
\end{adjustbox}
\end{table}

Adding topological features to TSFresh raised the mean balanced accuracy of the eight
detectors at every level under logistic regression and at levels 2 to 4 under gradient
boosting; with one cause under gradient boosting, the gain ($+0.008$) was not significant
(Table~\ref{tab:complement}, Fig.~\ref{fig:levels}c,d). With four causes the gain was $+0.029$
under logistic regression ($p<0.001$) and $+0.012$ under gradient boosting ($p=0.007$) and was
also significant in AUC; it exceeded the gain from the catch22 control under both classifiers
and in both measures ($p<0.001$). The observed gain grew from one to four causes under logistic
regression in both measures (balanced accuracy $+0.014$, $p=0.036$), but not significantly
under gradient boosting in either measure (balanced accuracy $+0.004$, $p=0.376$; AUC
$p=0.081$).

\label{sec:res-budget}

Part of this gain could be due to the 90 additional features alone. At an equal budget of 100
features selected by mutual information, the union top-100 was more accurate than the TSFresh
top-100 at every level under both classifiers (Tables~\ref{tab:complement}
and~\ref{tab:budget-full}): with four causes by $+0.024$ under logistic regression ($p<0.001$)
and $+0.012$ under gradient boosting ($p=0.004$), and the difference was also significant in
AUC. The difference grew with the number of causes in AUC ($p \le 0.020$) but not in balanced
accuracy ($p \ge 0.084$). With four causes, the union top-100 and the full TSFresh set
had similar balanced accuracy under both classifiers (Table~\ref{tab:budget-full}).
We did not test this comparison.

In the union top-100, seven of the eight detectors selected topological features well above
their share of 10.5\,\% in the pool, from 0.20 for linear trends and mean shifts to 0.37 for
stochastic trends; the trend-shift detector selected 0.04 (H11). The volatility detector,
expected to select the largest share, ranked third with 0.29. A share counts selected features
and does not measure their contribution to accuracy: the point-anomaly detector selected the
second-largest share (0.32), although topological features alone were less accurate than TSFresh for
point anomalies (Section~\ref{sec:res-cause}).

\subsection{Windowed statistical controls}
\label{sec:res-ws24}

\begin{table}[t]
\centering
\footnotesize
\setlength{\tabcolsep}{2.8pt}
\caption{Differences in mean balanced accuracy with one (L1) and four (L4) causes.
For each window control (W), H12 tests adding TDA to TSFresh (TS) + W, H13 compares
TS + TDA with TS + W, and H14 compares TDA with W. Primes indicate WS-48.
Parentheses give corrected standard errors (Nadeau--Bengio test, five folds). $^{*}p<0.05$, $^{**}p<0.01$. Tables~\ref{tab:levels-full}, \ref{tab:budget-full}
and~\ref{tab:ws24-full} give the means.}
\label{tab:ws24}
\begin{adjustbox}{max width=\textwidth}
\begin{tabular}{@{}lcccc@{}}
\toprule
& \multicolumn{2}{c}{Logistic regression} & \multicolumn{2}{c}{Gradient boosting} \\
\cmidrule(lr){2-3} \cmidrule(l){4-5}
Contrast & L1 & L4 & L1 & L4 \\
\midrule
\multicolumn{5}{l}{\emph{WS-24}} \\
Add TDA (H12) & +0.011 (0.003)$^{*}$ & +0.024 (0.002)$^{**}$ & +0.011 (0.002)$^{**}$ & +0.012 (0.003)$^{*}$ \\
TS + TDA vs. TS + W (H13) & --- & +0.021 (0.002)$^{**}$ & --- & +0.010 (0.003)$^{*}$ \\
TDA vs. W (H14) & +0.008 (0.004) & +0.038 (0.001)$^{**}$ & $-$0.002 (0.003) & +0.017 (0.003)$^{**}$ \\
\midrule
\multicolumn{5}{l}{\emph{WS-48}} \\
Add TDA (H12$'$) & +0.007 (0.001)$^{**}$ & +0.016 (0.002)$^{**}$ & +0.006 (0.002)$^{*}$ & +0.008 (0.002)$^{*}$ \\
TS + TDA vs. TS + W (H13$'$) & --- & +0.011 (0.002)$^{**}$ & --- & +0.004 (0.003) \\
TDA vs. W (H14$'$) & $-$0.015 (0.002)$^{**}$ & +0.012 (0.002)$^{**}$ & $-$0.017 (0.004)$^{**}$ & $-$0.011 (0.001)$^{**}$ \\
\bottomrule
\end{tabular}
\end{adjustbox}
\end{table}

Adding topological features to TSFresh and WS-24 improved balanced accuracy and
AUC significantly at every level under both classifiers (Table~\ref{tab:ws24-full}).
With four causes, the gains in mean balanced accuracy were $+0.024$ under logistic
regression ($p<0.001$) and $+0.012$ under gradient boosting ($p=0.011$) (H12).
Including local roughness in the baseline (WS-48) reduced these gains to $+0.016$
($p=0.001$) and $+0.008$ ($p=0.025$), respectively (H12$'$). Both classifiers still
benefited at every level. With four causes, gradient boosting achieved the highest
mean balanced accuracy using TSFresh, WS-48 and topological features together
(Tables~\ref{tab:ws24} and~\ref{tab:ws24-full}).

When added to TSFresh, topological features outperformed WS-24 on both measures
with four causes (H13). The advantage in balanced accuracy was significant under
logistic regression ($p<0.001$) and gradient boosting ($p=0.024$). Against WS-48,
it remained significant under logistic regression ($p=0.009$) but not under gradient
boosting ($p=0.184$) (H13$'$).

Used alone, TDA-90 and WS-24 did not differ significantly with one cause. Under both
classifiers, TDA-90 was more accurate with four causes and lost less accuracy from one
to four causes ($p \le 0.013$, H14). WS-48 outperformed TDA-90 with one
cause under both classifiers and with four causes under gradient boosting
(H14$'$, Table~\ref{tab:ws24}).

\subsection{Independent confirmation}
\label{sec:res-confirm}

\begin{table}[t]
\centering
\small
\setlength{\tabcolsep}{3pt}
\caption{Independent replication at level~4. Differences in balanced accuracy average eight detectors except for C5 (V) and C6 (M). Intervals are marginal 95\% intervals with corrected standard errors and four degrees of freedom. Holm adjustment covers C1--C6 across both classifiers (12 tests) and H12/H13 separately (4 tests). The last column gives the main-sample difference for comparison. TS denotes TSFresh-771 and TDA denotes TDA-90.}
\label{tab:replication}
\begin{adjustbox}{max width=\textwidth}
\begin{tabular}{@{}llrrrrr@{}}
\toprule
Test & Comparison & $\Delta$ & 95\% interval & Raw $p$ & Holm $p$ & Main $\Delta$ \\
\midrule
\multicolumn{7}{@{}l}{\emph{Logistic regression}} \\
C1 & TS + TDA vs TS & +0.026 & [+0.021, +0.030] & $<$0.001 & 0.001 & +0.029 \\
C2 & Union vs TS, top 100 & +0.023 & [+0.019, +0.028] & $<$0.001 & 0.002 & +0.024 \\
C3 & Add TDA to TS + WS-48 & +0.015 & [+0.010, +0.019] & 0.001 & 0.010 & +0.016 \\
C4 & TS + TDA vs TS + WS-48 & +0.010 & [+0.004, +0.016] & 0.012 & 0.054 & +0.011 \\
C5 & C1 for volatility & +0.084 & [+0.052, +0.116] & 0.002 & 0.013 & +0.095 \\
C6 & C1 for mean shift & +0.040 & [+0.026, +0.053] & 0.001 & 0.010 & +0.043 \\
\addlinespace[2pt]
H12 & Add TDA to TS + WS-24 & +0.022 & [+0.014, +0.029] & 0.001 & 0.005 & +0.024 \\
H13 & TS + TDA vs TS + WS-24 & +0.019 & [+0.009, +0.029] & 0.006 & 0.011 & +0.021 \\
\midrule
\multicolumn{7}{@{}l}{\emph{Gradient boosting}} \\
C1 & TS + TDA vs TS & +0.011 & [+0.005, +0.018] & 0.009 & 0.054 & +0.012 \\
C2 & Union vs TS, top 100 & +0.013 & [+0.005, +0.021] & 0.010 & 0.054 & +0.012 \\
C3 & Add TDA to TS + WS-48 & +0.007 & [+0.00006, +0.014] & 0.049 & 0.098 & +0.008 \\
C4 & TS + TDA vs TS + WS-48 & +0.004 & [$-$0.001, +0.008] & 0.073 & 0.098 & +0.004 \\
C5 & C1 for volatility & +0.043 & [+0.013, +0.073] & 0.017 & 0.054 & +0.049 \\
C6 & C1 for mean shift & +0.028 & [+0.019, +0.038] & 0.001 & 0.010 & +0.026 \\
\addlinespace[2pt]
H12 & Add TDA to TS + WS-24 & +0.011 & [+0.006, +0.015] & 0.002 & 0.007 & +0.012 \\
H13 & TS + TDA vs TS + WS-24 & +0.008 & [+0.003, +0.012] & 0.010 & 0.011 & +0.010 \\
\bottomrule
\end{tabular}
\end{adjustbox}
\end{table}

In the independent sample (seed~726041), adding topological features to TSFresh
improved mean balanced accuracy under logistic regression (C1, $+0.026$).
For this classifier, five of the six contrasts remained significant after Holm
adjustment across the twelve primary tests (Table~\ref{tab:replication}).
The gain persisted at an equal feature budget (C2) and when the baseline included
WS-48 (C3). Detection improved for both volatility (C5) and mean shifts (C6),
with the largest gain for volatility. Only the difference between adding topological
features and adding WS-48 to TSFresh (C4) fell short of significance after adjustment
(unadjusted $p=0.012$, adjusted $p=0.054$).

Under gradient boosting, all six differences were positive, but only the gain for
mean shifts remained significant (C6, $+0.028$, adjusted $p=0.010$).
For C1, C2, C3 and C5, unadjusted $p$ values were below 0.05 and adjusted values
ranged from 0.054 to 0.098. For both classifiers, the estimates were close to those
in the main sample (Table~\ref{tab:replication}, last column).

H12 and H13 were significant under both classifiers after separate adjustment across
the four secondary tests. Extending the Holm adjustment to all sixteen tests left
the decisions for C1--C6 unchanged. H12 remained significant under both classifiers,
as did H13 under logistic regression. Under gradient boosting, H13 no longer reached
significance (adjusted $p=0.063$).
As in the main sample, all ten focal comparisons were significant in the seed-42 sample
(H1, H5, H9, H12 and H12$'$ under both classifiers, Table~\ref{tab:hypotheses}).

\subsection{Cause-specific differences}
\label{sec:res-cause}

\begin{figure}[t]
  \centering
  \includegraphics[width=\textwidth]{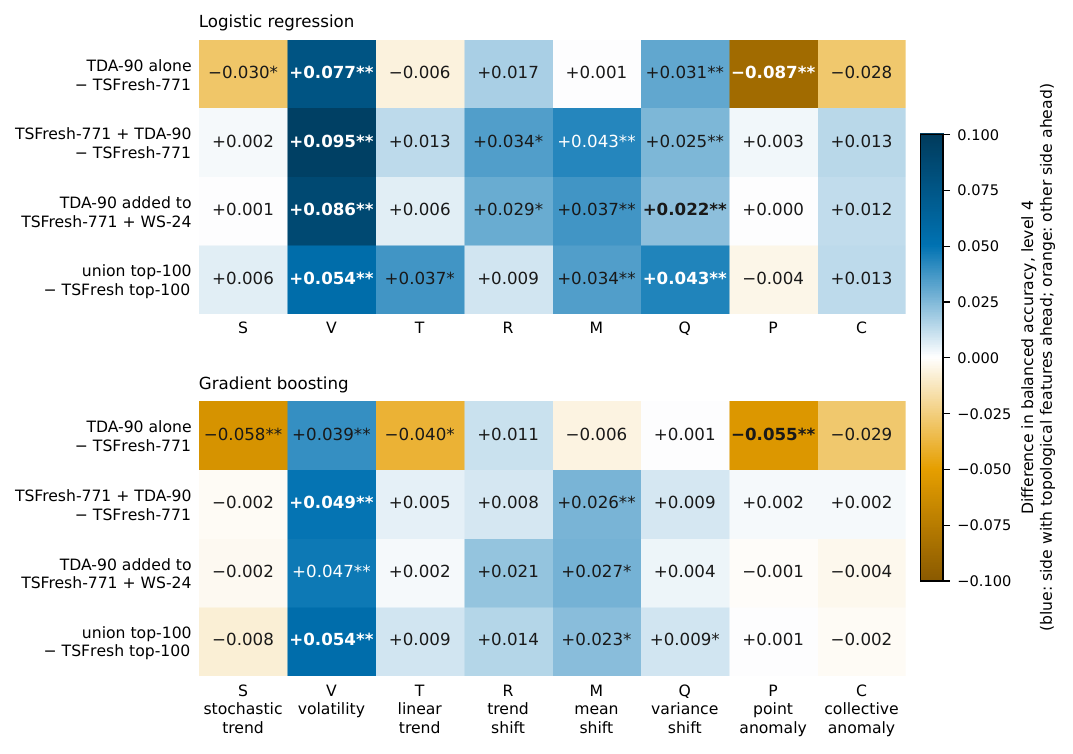}
  \caption{Differences in balanced accuracy per detector at level~4, main sample, under logistic regression (top) and
  gradient boosting (bottom). Rows: TDA-90 alone minus TSFresh-771 (H4); the gain from
  adding TDA-90 to TSFresh-771 (H8); the gain from adding TDA-90 to TSFresh-771 + WS-24 (H15);
  union top-100 minus TSFresh top-100. Blue cells favor the side with topological features and
  orange cells the other side, in the colors of Fig.~\ref{fig:levels}. $^{*}p<0.05$, $^{**}p<0.01$, Nadeau--Bengio test, 5 folds, not adjusted for the number of
  detectors; values in bold remain significant after Holm adjustment over the 32 tests of each
  classifier.}
  \label{fig:per-cause}
\end{figure}

We report unadjusted $p$ values for the 32 comparisons per classifier in
Fig.~\ref{fig:per-cause} and indicate which remain significant after Holm adjustment.
With four causes, topological features improved volatility detection in every
comparison under both classifiers (Fig.~\ref{fig:per-cause}, unadjusted $p \le 0.006$),
consistent with H4 and H8. After Holm adjustment across the 32 tests per classifier,
all four gains remained significant under logistic regression and two under
gradient boosting.

For mean shifts, H4 predicted an advantage for topological features alone, but the
individual sets did not differ significantly. Adding topological features to TSFresh gave
the second-largest gain after volatility ($+0.043$ under logistic regression and
$+0.026$ under gradient boosting, unadjusted $p \le 0.005$). Neither gain remained
significant after adjustment across the 32 tests. The independent replication tested
this gain as C6 among twelve primary tests (Section~\ref{sec:res-confirm}).

As H4 predicted, TDA-90 alone was less accurate than TSFresh for point anomalies
($-0.087$ under logistic regression and $-0.055$ under gradient boosting, both
significant after adjustment). Adding topological features to TSFresh made no
significant difference. As more causes co-occurred, accuracy rose with TSFresh
alone and fell with topological features alone. The generator scales point anomalies
with the spread introduced by other causes (Section~\ref{sec:data-causes}).
In the main sample, 87--94\,\% of point anomalies also produced the largest first
difference in their series (Table~\ref{tab:visibility}).

Under logistic regression, two gains for variance shifts remained significant after
adjustment. One came from adding topological features to TSFresh + WS-24, the other
from allowing their selection at a fixed feature count.
No gain for stochastic trends, linear trends, trend shifts or collective anomalies
survived adjustment. Variance shifts contributed little to the overall differences.
Both individual sets achieved balanced accuracy above 0.96 at every level. Among the 6{,}500 level-4 series, the
trend-shift and variance-shift detectors each had 1{,}000 positives from two classes,
fewer and less varied than for other detectors.

With TSFresh and WS-48 as the baseline (H15$'$), gains for volatility and mean
shifts were smaller ($+0.057$ and $+0.029$ under logistic regression, $+0.028$
and $+0.022$ under gradient boosting, unadjusted $p \le 0.015$).
Under gradient boosting, no other detector showed a significant gain in this comparison.

\subsection{Where the topological gain comes from (exploratory)}
\label{sec:res-ablation}

Sections~\ref{sec:res-ablation} to~\ref{sec:res-diagnosis} report exploratory analyses; the
$p$ values given there are descriptive.

\begin{table}[!ht]
\centering
\footnotesize
\setlength{\tabcolsep}{3.4pt}
\caption{Change in mean balanced accuracy across eight detectors at level~4.
We add each block to TSFresh + WS-24 or remove it from TSFresh + WS-24 + TDA.
A negative change after removal indicates a loss. Parentheses give corrected standard errors (Nadeau--Bengio test, five folds). $^{*}p<0.05$, $^{**}p<0.01$. Tests are exploratory and
unadjusted. Table~\ref{tab:ablation-full} gives level~1 means, level~4 detector results
and the seed-42 comparisons.}
\label{tab:ablation}
\begin{adjustbox}{max width=\textwidth}
\begin{tabular}{@{}lcccc@{}}
\toprule
& \multicolumn{2}{c}{Logistic regression} & \multicolumn{2}{c}{Gradient boosting} \\
\cmidrule(lr){2-3} \cmidrule(l){4-5}
Block & Add & Remove & Add & Remove \\
\midrule
B1 Rips $H_0$ amplitude & +0.017 (0.001)$^{**}$ & $-$0.008 (0.002)$^{*}$ & +0.006 (0.002) & $-$0.003 (0.002) \\
B2 Rips $H_0$ entropy & +0.008 (0.001)$^{**}$ & $-$0.001 (0.001) & +0.003 (0.002) & $-$0.002 (0.002) \\
B3 Rips $H_1$ & +0.010 (0.002)$^{**}$ & $-$0.001 (0.001) & +0.004 (0.002) & 0.000 (0.002) \\
B4 Windowed sublevel & +0.008 (0.002)$^{**}$ & $-$0.002 (0.001) & +0.002 (0.001) & $-$0.001 (0.002) \\
B5 Whole-series sublevel & +0.001 (0.001) & 0.000 (0.001) & 0.000 (0.002) & 0.000 (0.001) \\
\bottomrule
\end{tabular}
\end{adjustbox}
\end{table}

Under logistic regression, the amplitude summaries of the Rips $H_0$ diagrams (B1)
accounted for most of the gain with four causes (Table~\ref{tab:ablation}).
Adding this block alone to TSFresh and WS-24 raised mean balanced accuracy across
the eight detectors by $+0.017$. It was the only block whose removal from the full
model significantly reduced the level-4 mean ($-0.008$). For both volatility and mean shifts, accuracy rose when we added this block
and fell when we removed it.

Rips $H_0$ entropy (B2), Rips $H_1$ (B3) and windowed sublevel summaries (B4)
also improved the mean when added separately, but removing any of them had no
significant effect on the mean. The whole-series block (B5) added little.

Under gradient boosting, no single addition or removal significantly changed the
level-4 mean in the main sample. The contributions varied by detector. For volatility,
only the windowed sublevel block gave a significant gain when added alone, and removing
the entropy summaries reduced accuracy. For mean shifts, the amplitude summaries
gave the largest gain. In the seed-42 sample, adding B1, B2 or B3 separately produced
small but significant gains in the level-4 mean under gradient boosting
(Table~\ref{tab:ablation-full}).

Removing B3 did not significantly reduce the level-4 mean in either sample under
either classifier. At level~1, however, its removal reduced the gradient-boosting
mean by 0.002 in the main sample (unadjusted $p=0.025$).

For volatility at level~4 in the seed-42 sample, the standard deviation of Rips
$H_0$ entropy across windows had the highest direction-free AUC among individual
topological features, close to that of the best individual TSFresh feature
(Table~\ref{tab:single-auc}).

\subsection{Comparison with classical tests (exploratory)}
\label{sec:res-interpret}
\label{sec:protocol-tests}

We compared the learned detectors with seven classical tests, each targeting one
mechanism (Appendix~\ref{app:tests}). We excluded collective anomalies because no
standard single test was available. We applied each test in one fixed specification
at the 5\,\% level to the standardized seed-42 series and scored it on the same folds
as the learned detectors. We did not evaluate sequential combinations of tests.

Across the seven mechanisms, mean balanced accuracy of the classical tests fell from
0.801 with one cause to 0.533 with four, close to chance (Table~\ref{tab:tests}).
For gradient boosting with topological features, TSFresh or their combination,
the corresponding ranges were 0.936--0.966 and 0.851--0.872. The primary augmented
Dickey--Fuller (ADF) test included a constant but no deterministic trend. Adding a trend
term gave balanced accuracies of 0.807 with one cause and 0.507 with four.

Most tests also responded to other mechanisms (Table~\ref{tab:tests-cross}).
With four causes, the tests for stochastic trends, linear trends, trend shifts, mean
shifts and point anomalies each flagged more than 90\,\% of all series.
On the stationary class, 71\,\% of series triggered none of the seven tests.
Under gradient boosting, the proportions left unflagged were 62\,\% with topological
features alone, 74\,\% with TSFresh alone and 75\,\% with the combined set.
Under logistic regression, the range was 33--70\,\%.

\subsection{Other generators and other event positions (exploratory)}
\label{sec:res-xgen}

We fitted each detector once on all 36{,}000 seed-42 series and applied it without
adaptation to three external samples (Table~\ref{tab:xgen}).

For the first sample (panel~a), we used GutenTAG \citep{wenig2022timeeval}, an anomaly
generator developed independently of BeTiSe. We generated 760 series of length 500
from white noise, a smoothed random walk or a linear trend. Each injected event
was a mean shift, a variance shift, a point anomaly or a collective anomaly (an offset
or a constant platform). For linear trends, we also considered a slope reversal. Each combination
had 40 series, with events in the middle fifth and magnitudes in the BeTiSe ranges.
Since none contained volatility, we assessed only specificity for that detector.

The second sample (panel~b) comprised 800 series with an AR or ARMA base, 200 per
condition. Positive cases exhibited stochastic volatility or Markov-switching variance.
Negative cases had either no change or a single variance break.
For the third sample (panel~c), we repeated the GutenTAG design with 1{,}900 series
and placed events uniformly over $[0.15, 0.85]$ of the series length.

\begin{table}[t]
\centering
\footnotesize
\setlength{\tabcolsep}{3pt}
\caption{Detectors applied without refitting to series from other generators (Section~\ref{sec:res-xgen}). (a)~760 GutenTAG series with causes injected in the middle fifth: balanced accuracy, and for volatility, which no series contains, the specificity. (b)~800 series with volatility from stochastic volatility (SV) or Markov-switching variance (MS), with no-change and variance-break controls: sensitivity or specificity of the V detector, and its balanced accuracy. (c)~1\,900 GutenTAG series with events placed uniformly in [0.15, 0.85] of the length: balanced accuracy for the event detectors and specificity for V. In (a) and (c), R is evaluated only on linear-trend bases (280 and 700 series). Test: the classical test of Table~\ref{tab:tests-def} for the cause, one fixed specification at the 5\,\% level (ARCH-LM for V); no test was applied to the trend shifts of these series, and collective anomalies have no standard test.}
\label{tab:xgen}
\begin{adjustbox}{max width=\textwidth}
\begin{tabular}{l r ccccc}
\toprule
& & \multicolumn{2}{c}{TSFresh-771 + TDA-90} & \multicolumn{2}{c}{TSFresh-771} & \\
\cmidrule(lr){3-4}\cmidrule(lr){5-6}
Cause & With/without & HGB & LR & HGB & LR & Test \\
\midrule
\multicolumn{7}{l}{\emph{(a) GutenTAG, middle fifth}} \\
S stochastic trend & 240/520 & 0.979 & 0.976 & 0.983 & 0.972 & 0.675 \\
T linear trend & 240/520 & 0.882 & 0.888 & 0.872 & 0.885 & 0.709 \\
R trend shift & 40/240 & 1.000 & 1.000 & 1.000 & 0.998 & --- \\
M mean shift & 120/640 & 0.970 & 0.958 & 0.979 & 0.939 & 0.627 \\
Q variance shift & 120/640 & 0.900 & 0.871 & 0.767 & 0.833 & 0.988 \\
P point anomaly & 120/640 & 0.964 & 0.964 & 0.952 & 0.921 & 0.741 \\
C collective anomaly & 240/520 & 0.861 & 0.780 & 0.833 & 0.751 & --- \\
V volatility (specificity) & 0/760 & 0.904 & 0.857 & 0.829 & 0.730 & 0.626 \\
\addlinespace
\multicolumn{7}{l}{\emph{(b) Volatility-positive transfer, V detector}} \\
Sensitivity, SV & 200 & 0.920 & 0.950 & 0.930 & 0.855 & 0.900 \\
Sensitivity, MS & 200 & 0.920 & 0.955 & 0.920 & 0.905 & 0.970 \\
Specificity, no change & 200 & 0.915 & 0.885 & 0.905 & 0.810 & 0.940 \\
Specificity, variance break & 200 & 1.000 & 1.000 & 0.995 & 0.990 & 0.000 \\
Balanced accuracy & 400/400 & 0.939 & 0.948 & 0.938 & 0.890 & 0.703 \\
\addlinespace
\multicolumn{7}{l}{\emph{(c) GutenTAG, events in [0.15, 0.85]}} \\
R trend shift & 100/600 & 0.883 & 0.866 & 0.861 & 0.884 & --- \\
M mean shift & 300/1600 & 0.880 & 0.884 & 0.781 & 0.797 & 0.619 \\
Q variance shift & 300/1600 & 0.828 & 0.838 & 0.723 & 0.805 & 0.983 \\
P point anomaly & 300/1600 & 0.915 & 0.956 & 0.848 & 0.917 & 0.747 \\
C collective anomaly & 600/1300 & 0.832 & 0.778 & 0.811 & 0.750 & --- \\
V volatility (specificity) & 0/1900 & 0.857 & 0.840 & 0.744 & 0.686 & 0.646 \\
\bottomrule
\end{tabular}
\end{adjustbox}
\end{table}

On the GutenTAG series with central events, the combined detectors outperformed the
classical tests for stochastic trends, linear trends, mean shifts and point anomalies.
The cumulative-sum test of squared residuals detected all 120 variance shifts.
The combined detector under gradient boosting detected 96.
The tests also flagged many series with other causes. For example, the ADF test flagged
95--100\,\% of linear-trend series as having a stochastic trend.

We scored the trend-shift detector only on linear-trend bases and did not apply
the corresponding classical test in the GutenTAG experiments. On random walks
without an added event, the proportion flagged for a trend shift was 0.93.

In the external volatility experiment, the combined detector and the Lagrange
multiplier test for ARCH effects (ARCH-LM) detected similar numbers of positive cases.
The detector flagged no variance breaks as volatility, whereas ARCH-LM flagged them all. Across positive and negative cases, balanced accuracy was 0.939
for the combined detector under gradient boosting and 0.703 for ARCH-LM. Adding
topological features to TSFresh raised balanced accuracy from 0.890 to 0.948 under logistic
regression but made little difference under gradient boosting.

When GutenTAG events were spread over $[0.15, 0.85]$, adding topological features
to TSFresh improved mean-shift detection under both classifiers. For variance
shifts, the classical test remained the most accurate.

\label{sec:res-position}
\begin{figure}[t]
  \centering
  \includegraphics[width=0.85\textwidth]{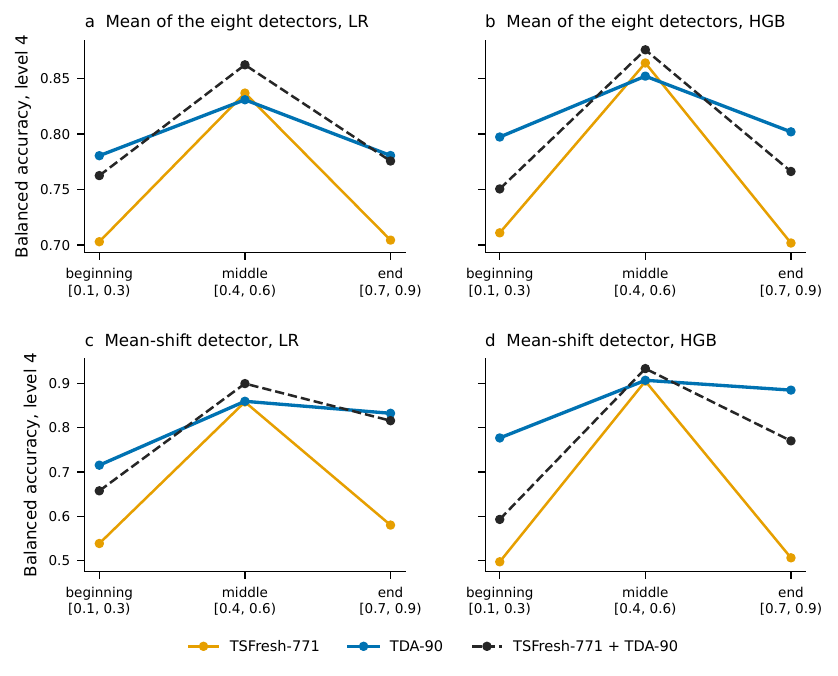}
  \caption{Event position (exploratory). Balanced accuracy at level~4 of detectors fitted on the
  seed-42 sample, whose events lie in the middle fifth, applied unchanged to three versions of a
  new sample with breaks and anomalies at different positions. (a,~b) Mean of the eight
  detectors; (c,~d) mean-shift detector; logistic regression (a,~c) and gradient boosting (b,~d).
  Values: Table~\ref{tab:position-full}.}
  \label{fig:position}
\end{figure}

We applied the centrally trained detectors to three versions of a BeTiSe sample (seed~2031)
with events in $[0.1, 0.3)$, $[0.4, 0.6)$, or $[0.7, 0.9)$ of the series length
(Fig.~\ref{fig:position}). Event magnitude can also vary with position. For example,
the size of a mean shift depends on the standard deviation of the pre-break segment
(Table~\ref{tab:generator}).

Moving events away from the center reduced mean balanced accuracy across the eight
detectors at level~4 for every feature set, although some detectors did not lose accuracy.
Under both classifiers, topological features alone lost less accuracy than TSFresh
alone and outperformed the combined set at both unseen positions
(Table~\ref{tab:position-full}). Under gradient boosting, the loss with topological
features alone was 0.098 smaller than with TSFresh alone for early events (95\,\% interval $[0.092, 0.104]$) and 0.112 smaller for late events
($[0.106, 0.118]$). We obtained these intervals by paired bootstrap with 2{,}000
resamples stratified by class, holding the fitted detectors fixed.

The difference was particularly clear for mean shifts under gradient boosting.
At both unseen positions, balanced accuracy fell to near chance with TSFresh alone
but remained well above chance with topological features alone.
These findings concern detectors trained on central events and applied to unseen
positions. They do not establish invariance to event position.

\subsection{Set-level diagnosis (exploratory)}
\label{sec:res-diagnosis}

\begin{table}[!t]
\centering
\footnotesize
\setlength{\tabcolsep}{6pt}
\caption{Set-level diagnosis with TSFresh + TDA. The direct rule uses a threshold of 0.5.
The constrained rule selects the highest-scoring admissible set (Eq.~\ref{eq:decode}).
Exact match requires all eight decisions to be correct. Micro-F1 pools the eight labels.
\emph{All} covers levels 0--5. False alarms refer to stationary series (level~0). Both rules share
the same probabilities, Brier score and ten-bin ECE. Table~\ref{tab:setlevel-full} gives
Hamming accuracy and results for the individual sets.}
\label{tab:setlevel}
\begin{adjustbox}{max width=\textwidth}
\begin{tabular}{@{}llcccc@{}}
\toprule
& & \multicolumn{2}{c}{Exact match} & \multicolumn{2}{c}{Micro-F1} \\
\cmidrule(lr){3-4}\cmidrule(l){5-6}
Classifier & Level & Direct & Constrained & Direct & Constrained \\
\midrule
HGB & 1 & 0.672 & 0.673 & 0.823 & 0.825 \\
 & 2 & 0.532 & 0.541 & 0.858 & 0.860 \\
 & 3 & 0.467 & 0.487 & 0.874 & 0.876 \\
 & 4 & 0.400 & 0.433 & 0.888 & 0.889 \\
 & All & 0.500 & 0.517 & 0.873 & 0.874 \\
\multicolumn{6}{l}{Stationary false alarms (direct 0.236, constrained 0.236). Brier 0.059, ECE 0.030} \\
\addlinespace
LR & 1 & 0.533 & 0.535 & 0.748 & 0.754 \\
 & 2 & 0.440 & 0.447 & 0.821 & 0.825 \\
 & 3 & 0.397 & 0.420 & 0.853 & 0.856 \\
 & 4 & 0.353 & 0.390 & 0.874 & 0.877 \\
 & All & 0.420 & 0.438 & 0.846 & 0.850 \\
\multicolumn{6}{l}{Stationary false alarms (direct 0.302, constrained 0.302). Brier 0.073, ECE 0.038} \\
\bottomrule
\end{tabular}
\end{adjustbox}
\end{table}

With four causes, most individual decisions were correct, yet fewer than half
of the series had an exact match. An exact match requires eight correct decisions.
With the combined set on the main sample, the constrained rule~\eqref{eq:decode}
yielded more exact matches than the direct rule at levels 1--4 (Table~\ref{tab:setlevel}).
At level~4, it achieved 43\,\% exact matches under gradient boosting and 39\,\% under
logistic regression, with 89\,\% and 88\,\% of individual decisions correct, respectively (Table~\ref{tab:setlevel-full}b).

The detectors flagged almost every series with a cause. A single false alarm sufficed
to flag a stationary series. This occurred in 24\,\% of stationary series under gradient
boosting and 30\,\% under logistic regression. Table~\ref{tab:setlevel} also reports
Brier scores and expected calibration error (ECE). To compute ECE, we pooled predictions
across all eight detectors and outer folds in ten equal-width bins.

\begin{table}[!ht]
\centering
\footnotesize
\setlength{\tabcolsep}{2.5pt}
\caption{TSFresh-771 + TDA-90, direct rule. We fitted calibrators and thresholds on inner out-of-fold predictions. Alarms refer to level~0, micro-recall and exact match to levels 1--4, Brier and ECE to all levels. Changes are relative to the raw 0.5 rule, with corrected standard errors. $^{*}p<0.05$, $^{**}p<0.01$ (exploratory). The recall-matched rule uses raw scores. Table~\ref{tab:setlevel-full} gives results for fixed specificity targets and individual feature sets.}
\label{tab:calib}
\begin{adjustbox}{max width=\textwidth}
\begin{tabular}{ll ccc ccc cc}
\toprule
& & \multicolumn{3}{c}{Value} & \multicolumn{3}{c}{$\Delta$ to $p>0.5$} & & \\
\cmidrule(lr){3-5} \cmidrule(lr){6-8}
Clf. & Rule & Alarm & Recall & Exact & Alarm & Recall & Exact & Brier & ECE \\
\midrule
HGB & Raw, 0.5 & 0.236 & 0.906 & 0.499 & --- & --- & --- & 0.059 & 0.030 \\
 & Isotonic, 0.5 & 0.162 & 0.854 & 0.536 & $-$0.074 (0.019)$^{*}$ & $-$0.052 (0.003)$^{**}$ & +0.037 (0.005)$^{**}$ & 0.055 & 0.003 \\
 & Platt, 0.5 & 0.178 & 0.870 & 0.534 & $-$0.058 (0.011)$^{**}$ & $-$0.036 (0.001)$^{**}$ & +0.035 (0.003)$^{**}$ & 0.055 & 0.007 \\
 & Recall matched & 0.416 & 0.905 & 0.358 & +0.180 (0.032)$^{**}$ & $-$0.001 (0.001) & $-$0.141 (0.010)$^{**}$ & --- & --- \\
\addlinespace
LR & Raw, 0.5 & 0.302 & 0.893 & 0.418 & --- & --- & --- & 0.073 & 0.038 \\
 & Isotonic, 0.5 & 0.212 & 0.816 & 0.458 & $-$0.090 (0.021)$^{*}$ & $-$0.076 (0.004)$^{**}$ & +0.040 (0.004)$^{**}$ & 0.066 & 0.004 \\
 & Platt, 0.5 & 0.220 & 0.830 & 0.458 & $-$0.082 (0.019)$^{*}$ & $-$0.063 (0.001)$^{**}$ & +0.040 (0.003)$^{**}$ & 0.067 & 0.005 \\
 & Recall matched & 0.600 & 0.890 & 0.307 & +0.298 (0.031)$^{**}$ & $-$0.002 (0.001) & $-$0.111 (0.003)$^{**}$ & --- & --- \\
\bottomrule
\end{tabular}
\end{adjustbox}
\end{table}

With the combined set and the direct rule, calibration reduced false alarms at the
cost of lower recall (Table~\ref{tab:calib}). We fitted calibrators and thresholds
only on training folds and evaluated isotonic and Platt calibration at a threshold of 0.5.
Under gradient boosting, isotonic calibration lowered the stationary false-alarm rate
from 0.236 to 0.162. It also reduced ECE and increased the exact match rate across
levels 1--4, while recall fell from 0.906 to 0.854. Targeting 0.99 specificity per
detector reduced false alarms further but incurred a larger loss in recall (Table~\ref{tab:setlevel-full}d).

For the combined set, the recall-matched rule increased false alarms under both
classifiers. We set each threshold at the $q$-quantile of the detector's negative
scores. Using uncalibrated inner predictions, we chose the largest $q$ from 0.500
to 0.999 that preserved micro-recall at the 0.5 threshold. The match was approximate
on outer folds (levels 1--4). With topological features alone under logistic regression,
the same rule reduced false alarms without changing recall (Table~\ref{tab:setlevel-full}).
\section{Discussion and conclusion}
\label{sec:discussion}
\label{sec:conclusion}

\subsection{Interpretation}
\label{sec:disc-where}
Scoring one detector per cause at each level separated performance on isolated causes from
performance in combination. Adding topological features to TSFresh improved detection even at a fixed
feature count. The gain also persisted when the baseline included statistics of the same
windows, covering local level (WS-24) or both level and roughness (WS-48).
On the independent sample, we confirmed the overall gain under logistic regression.
Under gradient boosting, only the mean-shift gain remained significant after Holm adjustment
over the twelve primary tests. After adjustment, neither classifier showed a significant
difference between the two ways of augmenting TSFresh, with topological features or with
WS-48. Averaged over the eight detectors the gain is small, and it is
concentrated: the largest gains were for volatility and mean shifts (Fig.~\ref{fig:per-cause}),
and gains for stochastic trends, trends, and point anomalies were small or absent.

For volatility, the gains are consistent with the sensitivity of windowed Rips summaries to
local amplitude (Section~\ref{sec:background-rips}). In the block ablation under logistic
regression, the amplitude summaries of the Rips $H_0$ diagrams carried most of the gain and were
the only block whose removal significantly reduced the level-4 mean in the main sample.
Under gradient boosting, no single block changed this mean significantly on the main sample,
whereas adding the first three blocks alone raised it slightly on the seed-42 sample. Removing
Rips $H_1$ did not significantly reduce the level-4 mean under either classifier, which does not
establish that it is redundant. Under both classifiers the volatility gain was smaller on top of
WS-48 than on top of WS-24, consistent with a partial overlap between the information in the topological features
and local roughness statistics.

For mean shifts, combining topological features with TSFresh improved detection over TSFresh
alone. The two feature sets did not differ significantly when used separately. Adding a
constant to every value in a window translates its delay embedding without changing Rips
persistence, but a window that spans a mean shift changes its geometry, and in the ablation the
amplitude summaries gave the largest mean-shift gain under both classifiers. In the position
test, the mean-shift detector also lost less accuracy away from the center with topological
features alone than with TSFresh alone. These analyses are exploratory and do not establish the mechanism.

The gain grew from one to four causes under logistic regression but not significantly under
gradient boosting. Each classical test addresses one hypothesis in one fixed specification; on
the external simulations, the combined detectors were more accurate than the tests for every
cause with a test except variance shifts. In the volatility comparison, variance breaks
accounted for half the negative cases and ARCH-LM flagged them all. With only the no-change
controls, ARCH-LM ranks slightly ahead of both combined detectors in balanced accuracy
(Table~\ref{tab:xgen}, panel~b).

Recovering every cause in a series remained difficult even when most individual decisions
were correct. The combination constraints improved exact match but did not reduce the
fraction of stationary series with an alarm. For the combined set, calibration on the
training folds reduced false alarms at the cost of recall, and thresholds chosen on raw scores to
keep the recall increased them; thresholds after calibration were not optimized.

\subsection{Limitations and future work}
\label{sec:disc-limits}
The detectors were trained on series from one generator, with one series length and eight
specified mechanisms. Seasonality, contextual anomalies, and long memory are excluded, and each
series has at most one break and one anomaly. The design never combines a volatility model
with a variance shift, so we could not assess whether the detectors identify both when they co-occur.
Section~\ref{sec:res-xgen} applies the detectors
to series from a second generator, to volatility from mechanisms outside the first, and to
events away from the center, but all of these series are simulated, and we did not identify
observed data with reliable labels for these mechanisms. Classes differ between levels, so
changes in accuracy across levels partly reflect which combinations occur, and with four causes
the trend-shift and variance-shift detectors have positives from only two classes each.
The spike mode makes point anomalies conspicuous and ties their size to the spread of the
series; performance on smaller anomalies was not assessed.

Our inference rests on five folds per sample. The hypotheses were specified in stages, and only
the twelve primary tests on the independent sample are confirmatory (Section~\ref{sec:inference}).
We did not vary the parameters of TDA-90 ($E$, $\tau$, window width) or evaluate a superlevel
filtration. WS-48 adds roughness statistics to WS-24 but does not exhaust the descriptors of
local scale that could stand in for the topological summaries.

Future work should assess transfer to observed series and broaden the generating mechanisms to include seasonality and long memory. Hydroclimatic records are one such setting: early-warning indicators of critical transitions, such as rising variance and lag-1 autocorrelation, are themselves forms of non-stationarity \citep{scheffer2009early,dakos2012methods}, and whether detectors trained on simulated mechanisms transfer to such records remains to be tested. Comparisons with deep classifiers trained end to end \citep{ismailfawaz2019deep} and pretrained time-series embeddings \citep{goswami2024moment,choi2026nonstationarity} would assess alternative representations under the same protocol. Each detector is trained separately; methods that model dependence between the labels, such as classifier chains \citep{read2011classifier}, could be evaluated in the same way. Within the present simulation design, topological features complement statistical features, with the clearest gains in the detection of volatility and mean shifts.

\appendix
\counterwithin{table}{section} %
\counterwithin{figure}{section}
\let\origtable\table \let\endorigtable\endtable
\renewenvironment{table}[1][]{\origtable[H]}{\endorigtable}
\section{Generator settings}
\label{app:generator}
Table~\ref{tab:generator} lists how BeTiSe draws each cause. All parameters are BeTiSe's
defaults; the study sets only the classes, the series length, the number of series per class,
the spike mode of point anomalies, and the seeds. Breaks and anomalies are placed in the middle fifth of the series. The AR and ARMA
coefficients of the base are redrawn until the process is stationary and, for ARMA, also
invertible.
The GARCH ranges would admit $\alpha + \beta \ge 1$, but BeTiSe redraws the two
parameters until $\alpha + \beta < 1$, so every GARCH series has a finite unconditional
variance; the largest value of $\alpha + \beta$ among the 7{,}500 GARCH series of the main sample is 0.99986.

\begin{table}[t]
\centering
\footnotesize
\caption{Generator settings (BeTiSe~0.6.0; series of length 500; point anomalies in BeTiSe's spike mode, the other causes at the defaults). Each scenario has a distinct seed derived from the sample's master seed, the class name and the zero-based scenario index within that class. Rule: how each cause is drawn. Realized: 5th--95th percentiles across the series of the main sample that have the cause, from the series metadata. Positions are fractions of the series length. $u$ and $s$ are independent uniform draws; sd is a standard deviation of the series at the stage the overlay is applied.}
\label{tab:generator}
\begin{tabular}{l >{\raggedright\arraybackslash}p{0.52\linewidth} >{\raggedright\arraybackslash}p{0.30\linewidth}}
\toprule
Cause & Rule & Realized \\
\midrule
Base & AR($p$) or ARMA($p,q$), $p,q \in \{1,\dots,5\}$, coefficients drawn from $[-0.9, 0.9]$ and redrawn until the process is stationary (ARMA: also invertible) & AR coefficients $-0.74$ to $0.68$; $p=1$ in 36\,\% \\
S & random walk ($\sigma = 1$) or ARI($p$,1), $p$ and coefficients as for the base & 9\,000 random walk, 9\,000 ARI \\
V & GARCH(1,1): $\omega \in [0.3, 0.6]$, $\alpha \in [0.4, 0.6]$, $\beta \in [0.2, 0.5]$, redrawn until $\alpha + \beta < 1$; EGARCH(1,1): $\omega \in [0.1, 0.3]$, $\alpha \in [0.2, 0.4]$, $\gamma \in [-0.3, 0.3]$, $\beta \in [0.75, 0.9]$ & 7\,500 GARCH, 7\,500 EGARCH \\
T & slope $|b| \in [0.01, 0.1]$ with random sign, intercept in $[-1, 1]$ & $|b|$ $0.015$ to $0.096$; upward 50\,\% \\
R & the slope of the linear trend reverses sign at one break & break at $0.41$ to $0.59$ of the length \\
M & one break; jump $= u \cdot s \cdot \mathrm{sd}$(segment before the break), $u \in [1.5, 3]$, $s \in [1, 3]$, random sign & break at $0.41$ to $0.59$ of the length \\
Q & one break; the residual after it is multiplied or divided by $u \cdot s$, $u \in [1.5, 3]$, $s \in [2, 5]$ & break at $0.41$ to $0.59$ of the length \\
P & spike mode: one value set to the series mean $\pm\, u \cdot s \cdot \max_t |x_t - \bar x|$, $u \in [1.1, 1.3]$, $s \in [1, 2]$, sign random & at $0.41$ to $0.59$ of the length \\
C & rectangular offset of length 5--9\,\% of the series, level $\pm\, u \cdot s \cdot$ local sd, $u \in [1, 1.75]$, $s \in [1, 2]$ & length 26 to 44 points; start at $0.41$ to $0.59$ \\
\bottomrule
\end{tabular}
\end{table}

\section{Hypothesis comparisons}
\label{app:hypotheses}
\begin{table}[t]
\centering
\footnotesize
\setlength{\tabcolsep}{3pt}
\caption{Exploratory comparisons of eight-detector means. TS denotes TSFresh-771 and TDA denotes TDA-90. Plus signs join feature sets. Differences are reported as the first value minus the second. The drop is the change from L1 to L4, with a positive contrast favoring the first set. H6 compares gains. Corrected standard errors are in parentheses. Stars denote unadjusted tests ($^{*}p<0.05$, $^{**}p<0.01$). See Fig.~\ref{fig:per-cause} for H4, H8 and H15, Section~\ref{sec:res-cause} for H15$'$, Section~\ref{sec:res-budget} for H11 and Table~\ref{tab:replication} for the replication.}
\label{tab:hypotheses}
\begin{adjustbox}{max width=\textwidth}
\begin{tabular}{@{}ll l cccc@{}}
\toprule
& & & \multicolumn{2}{c}{Main, balanced accuracy} & \multicolumn{2}{c}{Seed 42, balanced accuracy} \\
\cmidrule(lr){4-5}\cmidrule(l){6-7}
H & Contrast & Level & LR & HGB & LR & HGB \\
\midrule
H1 & TDA $-$ TS & drop & +0.044 (0.005)$^{**}$ & +0.012 (0.003)$^{*}$ & +0.048 (0.006)$^{**}$ & +0.020 (0.004)$^{**}$ \\
H2 & TDA $-$ TS & L4 & $-$0.003 (0.002) & $-$0.017 (0.002)$^{**}$ & +0.002 (0.002) & $-$0.010 (0.003)$^{*}$ \\
H3 & TDA $-$ catch22 & drop & $-$0.014 (0.007) & $-$0.001 (0.006) & $-$0.011 (0.009) & +0.002 (0.005) \\
H3 & TDA $-$ catch22 & L4 & +0.101 (0.005)$^{**}$ & +0.023 (0.004)$^{**}$ & +0.106 (0.004)$^{**}$ & +0.026 (0.002)$^{**}$ \\
H3 & TDA $-$ MiniRocket & drop & +0.059 (0.008)$^{**}$ & +0.026 (0.010) & +0.061 (0.006)$^{**}$ & +0.032 (0.005)$^{**}$ \\
H3 & TDA $-$ MiniRocket & L4 & +0.036 (0.002)$^{**}$ & +0.050 (0.003)$^{**}$ & +0.040 (0.002)$^{**}$ & +0.054 (0.002)$^{**}$ \\
H5 & (TS + TDA) $-$ TS & L4 & +0.029 (0.002)$^{**}$ & +0.012 (0.002)$^{**}$ & +0.029 (0.002)$^{**}$ & +0.013 (0.001)$^{**}$ \\
H6 & TDA gain, L4 $-$ L1 & drop & +0.014 (0.005)$^{*}$ & +0.004 (0.004) & +0.011 (0.004)$^{*}$ & $-$0.002 (0.003) \\
H7 & (TS + TDA) $-$ (TS + catch22) & L4 & +0.026 (0.001)$^{**}$ & +0.009 (0.001)$^{**}$ & +0.027 (0.002)$^{**}$ & +0.008 ($<$0.001)$^{**}$ \\
H9 & Union top-100 $-$ TSFresh top-100 & L4 & +0.024 (0.002)$^{**}$ & +0.012 (0.002)$^{**}$ & +0.025 (0.004)$^{**}$ & +0.013 (0.003)$^{**}$ \\
H10 & Union top-100 $-$ TSFresh top-100 & drop & +0.001 (0.003) & +0.005 (0.002) & +0.001 (0.004) & +0.002 (0.002) \\
H12 & Add TDA to (TS + WS-24) & L4 & +0.024 (0.002)$^{**}$ & +0.012 (0.003)$^{*}$ & +0.024 (0.002)$^{**}$ & +0.010 (0.003)$^{*}$ \\
H13 & (TS + TDA) $-$ (TS + WS-24) & L4 & +0.021 (0.002)$^{**}$ & +0.010 (0.003)$^{*}$ & +0.022 (0.002)$^{**}$ & +0.009 (0.001)$^{**}$ \\
H14 & TDA $-$ WS-24 & L1 & +0.008 (0.004) & $-$0.002 (0.003) & +0.008 (0.003)$^{*}$ & $-$0.004 (0.006) \\
H14 & TDA $-$ WS-24 & L4 & +0.038 (0.001)$^{**}$ & +0.017 (0.003)$^{**}$ & +0.045 (0.004)$^{**}$ & +0.022 (0.001)$^{**}$ \\
H14 & TDA $-$ WS-24 & drop & +0.030 (0.004)$^{**}$ & +0.019 (0.005)$^{*}$ & +0.037 (0.006)$^{**}$ & +0.026 (0.005)$^{**}$ \\
H12$'$ & Add TDA to (TS + WS-48) & L4 & +0.016 (0.002)$^{**}$ & +0.008 (0.002)$^{*}$ & +0.015 (0.002)$^{**}$ & +0.006 (0.002)$^{*}$ \\
H13$'$ & (TS + TDA) $-$ (TS + WS-48) & L4 & +0.011 (0.002)$^{**}$ & +0.004 (0.003) & +0.012 (0.001)$^{**}$ & +0.004 (0.002) \\
H14$'$ & TDA $-$ WS-48 & L1 & $-$0.015 (0.002)$^{**}$ & $-$0.017 (0.004)$^{**}$ & $-$0.014 (0.002)$^{**}$ & $-$0.021 (0.006)$^{*}$ \\
H14$'$ & TDA $-$ WS-48 & L4 & +0.012 (0.002)$^{**}$ & $-$0.011 (0.001)$^{**}$ & +0.021 (0.003)$^{**}$ & $-$0.004 (0.003) \\
H14$'$ & TDA $-$ WS-48 & drop & +0.026 (0.004)$^{**}$ & +0.007 (0.003) & +0.035 (0.003)$^{**}$ & +0.017 (0.004)$^{**}$ \\
\midrule
H & Contrast & Level & \multicolumn{2}{c}{Main, AUC} & \multicolumn{2}{c}{} \\
 & & & LR & HGB & \multicolumn{2}{c}{} \\
\midrule
H1 & TDA $-$ TS & drop & +0.032 (0.005)$^{**}$ & +0.003 (0.004) & \multicolumn{2}{c}{} \\
H2 & TDA $-$ TS & L4 & $-$0.002 (0.002) & $-$0.010 (0.002)$^{*}$ & \multicolumn{2}{c}{} \\
H3 & TDA $-$ catch22 & drop & $-$0.014 (0.005)$^{*}$ & +0.003 (0.003) & \multicolumn{2}{c}{} \\
H3 & TDA $-$ catch22 & L4 & +0.102 (0.003)$^{**}$ & +0.022 (0.002)$^{**}$ & \multicolumn{2}{c}{} \\
H3 & TDA $-$ MiniRocket & drop & +0.035 (0.008)$^{*}$ & +0.014 (0.008) & \multicolumn{2}{c}{} \\
H3 & TDA $-$ MiniRocket & L4 & +0.035 (0.003)$^{**}$ & +0.050 (0.004)$^{**}$ & \multicolumn{2}{c}{} \\
H5 & (TS + TDA) $-$ TS & L4 & +0.024 (0.001)$^{**}$ & +0.011 (0.001)$^{**}$ & \multicolumn{2}{c}{} \\
H6 & TDA gain, L4 $-$ L1 & drop & +0.013 (0.003)$^{*}$ & +0.006 (0.002) & \multicolumn{2}{c}{} \\
H7 & (TS + TDA) $-$ (TS + catch22) & L4 & +0.022 (0.001)$^{**}$ & +0.008 (0.001)$^{**}$ & \multicolumn{2}{c}{} \\
H9 & Union top-100 $-$ TSFresh top-100 & L4 & +0.025 (0.001)$^{**}$ & +0.013 (0.001)$^{**}$ & \multicolumn{2}{c}{} \\
H10 & Union top-100 $-$ TSFresh top-100 & drop & +0.010 (0.002)$^{**}$ & +0.007 (0.002)$^{*}$ & \multicolumn{2}{c}{} \\
H12 & Add TDA to (TS + WS-24) & L4 & +0.020 (0.001)$^{**}$ & +0.010 (0.001)$^{**}$ & \multicolumn{2}{c}{} \\
H13 & (TS + TDA) $-$ (TS + WS-24) & L4 & +0.018 (0.001)$^{**}$ & +0.009 (0.001)$^{**}$ & \multicolumn{2}{c}{} \\
H14 & TDA $-$ WS-24 & L1 & +0.006 (0.002) & $-$0.001 (0.002) & \multicolumn{2}{c}{} \\
H14 & TDA $-$ WS-24 & L4 & +0.049 (0.003)$^{**}$ & +0.021 (0.003)$^{**}$ & \multicolumn{2}{c}{} \\
H14 & TDA $-$ WS-24 & drop & +0.042 (0.004)$^{**}$ & +0.022 (0.004)$^{**}$ & \multicolumn{2}{c}{} \\
H12$'$ & Add TDA to (TS + WS-48) & L4 & +0.014 (0.001)$^{**}$ & +0.006 (0.001)$^{**}$ & \multicolumn{2}{c}{} \\
H13$'$ & (TS + TDA) $-$ (TS + WS-48) & L4 & +0.011 (0.001)$^{**}$ & +0.004 (0.001)$^{*}$ & \multicolumn{2}{c}{} \\
H14$'$ & TDA $-$ WS-48 & L1 & $-$0.012 (0.003)$^{*}$ & $-$0.009 (0.002)$^{**}$ & \multicolumn{2}{c}{} \\
H14$'$ & TDA $-$ WS-48 & L4 & +0.022 (0.002)$^{**}$ & $-$0.003 (0.001)$^{*}$ & \multicolumn{2}{c}{} \\
H14$'$ & TDA $-$ WS-48 & drop & +0.035 (0.005)$^{**}$ & +0.006 (0.002)$^{*}$ & \multicolumn{2}{c}{} \\
\bottomrule
\end{tabular}
\end{adjustbox}
\end{table}

\section{Full result tables}
\label{app:full}
\begin{table}[t]
\centering
\scriptsize
\setlength{\tabcolsep}{3pt}
\caption{Eight-detector means for individual sets and their changes from L1 to L4.
Corrected standard errors in parentheses (at most 0.009 for L1 and L4 balanced accuracy
in Fig.~\ref{fig:levels}a,b). Stars test the change (Nadeau--Bengio, five folds,
$^{*}p<0.05$, $^{**}p<0.01$). See Table~\ref{tab:hypotheses} for H1--H3.}
\label{tab:levels-full}
\begin{adjustbox}{max width=\textwidth}
\begin{tabular}{ll ccccc}
\toprule
Set & Clf. & L1 & L2 & L3 & L4 & L4 $-$ L1 \\
\midrule
\multicolumn{7}{l}{\emph{Balanced accuracy}} \\
TDA-90 & LR & 0.872 (0.005) & 0.861 (0.002) & 0.847 (0.003) & 0.831 (0.002) & $-$0.040 (0.006)$^{**}$ \\
TSFresh-771 & LR & 0.919 (0.002) & 0.882 (0.001) & 0.858 (0.001) & 0.835 (0.003) & $-$0.084 (0.004)$^{**}$ \\
catch22 & LR & 0.756 (0.004) & 0.763 (0.001) & 0.748 (0.001) & 0.731 (0.004) & $-$0.026 (0.005)$^{**}$ \\
WS-24 & LR & 0.864 (0.002) & 0.838 (0.001) & 0.808 (0.001) & 0.793 (0.003) & $-$0.071 (0.004)$^{**}$ \\
WS-48 & LR & 0.886 (0.003) & 0.863 (0.001) & 0.836 (0.002) & 0.820 (0.002) & $-$0.067 (0.003)$^{**}$ \\
TDA-90 & HGB & 0.918 (0.002) & 0.888 (0.002) & 0.868 (0.003) & 0.845 (0.001) & $-$0.073 (0.002)$^{**}$ \\
TSFresh-771 & HGB & 0.947 (0.003) & 0.914 (0.001) & 0.888 (0.001) & 0.862 (0.002) & $-$0.085 (0.004)$^{**}$ \\
catch22 & HGB & 0.894 (0.003) & 0.874 (0.002) & 0.849 (0.001) & 0.822 (0.004) & $-$0.072 (0.004)$^{**}$ \\
WS-24 & HGB & 0.920 (0.003) & 0.883 (0.001) & 0.853 (0.002) & 0.828 (0.003) & $-$0.093 (0.006)$^{**}$ \\
WS-48 & HGB & 0.935 (0.004) & 0.908 (0.001) & 0.878 (0.001) & 0.855 (0.001) & $-$0.080 (0.003)$^{**}$ \\
MiniRocket & ridge & 0.894 (0.009) & 0.870 (0.003) & 0.834 (0.002) & 0.795 (0.004) & $-$0.099 (0.010)$^{**}$ \\
\midrule
\multicolumn{7}{l}{\emph{ROC AUC}} \\
TDA-90 & LR & 0.935 (0.003) & 0.921 (0.001) & 0.909 (0.002) & 0.901 (0.002) & $-$0.034 (0.003)$^{**}$ \\
TSFresh-771 & LR & 0.969 (0.002) & 0.940 (0.001) & 0.921 (0.001) & 0.904 (0.002) & $-$0.066 (0.003)$^{**}$ \\
catch22 & LR & 0.819 (0.002) & 0.829 (0.002) & 0.816 (0.001) & 0.799 (0.002) & $-$0.020 (0.002)$^{**}$ \\
WS-24 & LR & 0.929 (0.002) & 0.902 (0.001) & 0.873 (0.001) & 0.852 (0.004) & $-$0.077 (0.002)$^{**}$ \\
WS-48 & LR & 0.947 (0.002) & 0.925 (0.001) & 0.899 (0.002) & 0.879 (0.003) & $-$0.069 (0.004)$^{**}$ \\
TDA-90 & HGB & 0.971 (0.001) & 0.945 (0.002) & 0.929 (0.002) & 0.916 (0.001) & $-$0.055 (0.002)$^{**}$ \\
TSFresh-771 & HGB & 0.984 (0.002) & 0.967 (0.001) & 0.947 (0.001) & 0.926 (0.002) & $-$0.058 (0.003)$^{**}$ \\
catch22 & HGB & 0.952 (0.004) & 0.935 (0.001) & 0.917 (0.001) & 0.894 (0.002) & $-$0.058 (0.004)$^{**}$ \\
WS-24 & HGB & 0.972 (0.002) & 0.949 ($<$0.001) & 0.923 (0.001) & 0.896 (0.003) & $-$0.077 (0.003)$^{**}$ \\
WS-48 & HGB & 0.981 (0.002) & 0.966 (0.001) & 0.943 (0.001) & 0.919 (0.001) & $-$0.061 (0.001)$^{**}$ \\
MiniRocket & ridge & 0.935 (0.007) & 0.926 (0.002) & 0.900 (0.001) & 0.866 (0.003) & $-$0.069 (0.008)$^{**}$ \\
\bottomrule
\end{tabular}
\end{adjustbox}
\end{table}
\begin{table}[t]
\centering
\footnotesize
\setlength{\tabcolsep}{2pt}
\caption{Level~4 gains by detector (mean balanced accuracy gains in Table~\ref{tab:complement}).
We add TDA or catch22 to TSFresh, or select 100 features from the union versus TSFresh alone.
Corrected standard errors in parentheses (Nadeau--Bengio, five folds, unadjusted
$^{*}p<0.05$, $^{**}p<0.01$). See Fig.~\ref{fig:per-cause} for Holm tests of the TDA
and top-100 gains in balanced accuracy.}
\label{tab:complement-full}
\begin{adjustbox}{max width=\textwidth}
\begin{tabular}{@{}lcccccc@{}}
\toprule
& \multicolumn{2}{c}{Add TDA} & \multicolumn{2}{c}{Add catch22} & \multicolumn{2}{c}{Top 100} \\
\cmidrule(lr){2-3}\cmidrule(lr){4-5}\cmidrule(l){6-7}
Detector & LR & HGB & LR & HGB & LR & HGB \\
\midrule
\multicolumn{7}{l}{\emph{Balanced accuracy}} \\
S & +0.002 (0.002) & $-$0.002 (0.005) & +0.002 (0.002) & +0.004 (0.004) & +0.006 (0.011) & $-$0.008 (0.006) \\
V & +0.095 (0.009)$^{**}$ & +0.049 (0.006)$^{**}$ & +0.004 (0.005) & +0.003 (0.009) & +0.054 (0.005)$^{**}$ & +0.054 (0.006)$^{**}$ \\
T & +0.013 (0.006) & +0.005 (0.004) & +0.005 (0.002) & 0.000 (0.004) & +0.037 (0.009)$^{*}$ & +0.009 (0.009) \\
R & +0.034 (0.007)$^{*}$ & +0.008 (0.006) & 0.000 (0.007) & +0.010 (0.009) & +0.009 (0.005) & +0.014 (0.010) \\
M & +0.043 (0.007)$^{**}$ & +0.026 (0.005)$^{**}$ & +0.011 (0.005) & +0.012 (0.006) & +0.034 (0.006)$^{**}$ & +0.023 (0.006)$^{*}$ \\
Q & +0.025 (0.005)$^{**}$ & +0.009 (0.004) & +0.001 (0.003) & +0.002 (0.004) & +0.043 (0.004)$^{**}$ & +0.009 (0.003)$^{*}$ \\
P & +0.003 (0.002) & +0.002 (0.001) & +0.002 (0.002) & +0.002 (0.002) & $-$0.004 (0.007) & +0.001 (0.001) \\
C & +0.013 (0.010) & +0.002 (0.005) & $-$0.006 (0.007) & $-$0.001 (0.004) & +0.013 (0.006) & $-$0.002 (0.003) \\
\midrule
\multicolumn{7}{l}{\emph{ROC AUC}} \\
S & +0.001 (0.001) & 0.000 ($<$0.001) & 0.000 ($<$0.001) & +0.001 ($<$0.001) & +0.003 (0.003) & $-$0.005 (0.002)$^{*}$ \\
V & +0.097 (0.004)$^{**}$ & +0.048 (0.004)$^{**}$ & +0.002 (0.001) & +0.010 (0.005) & +0.069 (0.005)$^{**}$ & +0.057 (0.005)$^{**}$ \\
T & +0.016 (0.005)$^{*}$ & +0.002 (0.003) & +0.004 (0.001)$^{*}$ & $-$0.003 (0.003) & +0.040 (0.007)$^{**}$ & +0.017 (0.004)$^{*}$ \\
R & +0.023 (0.003)$^{**}$ & +0.014 (0.003)$^{*}$ & +0.004 (0.002) & +0.009 (0.003)$^{*}$ & +0.021 (0.002)$^{**}$ & +0.016 (0.005)$^{*}$ \\
M & +0.029 (0.003)$^{**}$ & +0.013 (0.003)$^{**}$ & +0.009 (0.002)$^{*}$ & +0.008 (0.002)$^{*}$ & +0.033 (0.003)$^{**}$ & +0.014 (0.002)$^{**}$ \\
Q & +0.008 (0.001)$^{**}$ & 0.000 ($<$0.001)$^{*}$ & 0.000 ($<$0.001) & 0.000 ($<$0.001) & +0.016 (0.002)$^{**}$ & 0.000 ($<$0.001) \\
P & 0.000 ($<$0.001) & 0.000 ($<$0.001) & 0.000 ($<$0.001) & 0.000 ($<$0.001) & $-$0.001 (0.001) & 0.000 ($<$0.001) \\
C & +0.014 (0.002)$^{**}$ & +0.010 (0.002)$^{*}$ & $-$0.005 (0.001)$^{**}$ & +0.002 (0.001) & +0.020 (0.004)$^{**}$ & +0.006 (0.002) \\
\bottomrule
\end{tabular}
\end{adjustbox}
\end{table}
\begin{table}[t]
\centering
\scriptsize
\setlength{\tabcolsep}{3pt}
\caption{Mean performance at a fixed budget of 100 features per detector
(Table~\ref{tab:complement}). $\Delta$ compares the union with TSFresh alone.
The last panel gives balanced accuracy with all features for reference.
Corrected standard errors for the L1 and L4 balanced accuracy means are at most 0.004.
Parentheses give corrected standard errors (Nadeau--Bengio test, five folds). $^{*}p<0.05$, $^{**}p<0.01$.}
\label{tab:budget-full}
\begin{adjustbox}{max width=\textwidth}
\begin{tabular}{ll ccccc}
\toprule
Features & Clf. & L1 & L2 & L3 & L4 & L4 $-$ L1 \\
\midrule
\multicolumn{7}{l}{\emph{Balanced accuracy}} \\
TSFresh top-100 & LR & 0.902 (0.002) & 0.861 (0.004) & 0.835 (0.002) & 0.814 (0.003) &  \\
Union top-100 & LR & 0.925 (0.002) & 0.897 (0.002) & 0.868 (0.002) & 0.838 (0.004) &  \\
$\Delta$ & LR & +0.023 (0.003)$^{**}$ & +0.036 (0.003)$^{**}$ & +0.032 (0.001)$^{**}$ & +0.024 (0.002)$^{**}$ & +0.001 (0.003) \\
TSFresh top-100 & HGB & 0.943 (0.003) & 0.905 (0.001) & 0.875 (0.001) & 0.852 (0.002) &  \\
Union top-100 & HGB & 0.950 (0.002) & 0.922 ($<$0.001) & 0.891 (0.001) & 0.864 (0.001) &  \\
$\Delta$ & HGB & +0.007 (0.002)$^{*}$ & +0.017 (0.001)$^{**}$ & +0.015 (0.001)$^{**}$ & +0.012 (0.002)$^{**}$ & +0.005 (0.002) \\
\midrule
\multicolumn{7}{l}{\emph{ROC AUC}} \\
TSFresh top-100 & LR & 0.961 (0.003) & 0.923 (0.003) & 0.900 (0.001) & 0.878 (0.003) &  \\
Union top-100 & LR & 0.977 (0.001) & 0.954 (0.001) & 0.929 (0.001) & 0.903 (0.002) &  \\
$\Delta$ & LR & +0.015 (0.001)$^{**}$ & +0.031 (0.002)$^{**}$ & +0.029 (0.001)$^{**}$ & +0.025 (0.001)$^{**}$ & +0.010 (0.002)$^{**}$ \\
TSFresh top-100 & HGB & 0.984 (0.003) & 0.964 (0.001) & 0.938 (0.001) & 0.914 (0.002) &  \\
Union top-100 & HGB & 0.989 (0.001) & 0.974 (0.001) & 0.950 (0.001) & 0.927 (0.002) &  \\
$\Delta$ & HGB & +0.006 (0.002)$^{*}$ & +0.010 (0.001)$^{**}$ & +0.012 (0.001)$^{**}$ & +0.013 (0.001)$^{**}$ & +0.007 (0.002)$^{*}$ \\
\bottomrule
\end{tabular}
\end{adjustbox}
\par\medskip
\begin{adjustbox}{max width=\textwidth}
\begin{tabular}{@{}lcccc@{}}
\toprule
& \multicolumn{2}{c}{Logistic regression} & \multicolumn{2}{c}{Gradient boosting} \\
\cmidrule(lr){2-3} \cmidrule(l){4-5}
Full set & L1 & L4 & L1 & L4 \\
\midrule
TSFresh-771 & 0.919 & 0.835 & 0.947 & 0.862 \\
TSFresh-771 + TDA-90 & 0.933 & 0.863 & 0.955 & 0.874 \\
\bottomrule
\end{tabular}
\end{adjustbox}
\end{table}
\begin{table}[t]
\centering
\scriptsize
\setlength{\tabcolsep}{3pt}
\caption{Mean performance with window controls. $\Delta$ is the gain from adding TDA to
TSFresh plus WS-24 (H12) or WS-48 (H12$'$). The last column gives the change in gain.
See Tables~\ref{tab:levels-full} and~\ref{tab:budget-full} for individual sets and the full union.
Corrected standard errors of the L1 and L4 balanced accuracy means underlying
Table~\ref{tab:ws24} are at most 0.005. Parentheses give corrected standard errors (Nadeau--Bengio test, five folds). $^{*}p<0.05$, $^{**}p<0.01$. See Fig.~\ref{fig:per-cause}
and Section~\ref{sec:res-cause} for H15 and H15$'$.}
\label{tab:ws24-full}
\begin{adjustbox}{max width=\textwidth}
\begin{tabular}{ll ccccc}
\toprule
Clf. & Features & L1 & L2 & L3 & L4 & L4 $-$ L1 \\
\midrule
\multicolumn{7}{l}{\emph{Balanced accuracy}} \\
LR & TSFresh-771 + WS-24 & 0.925 (0.001) & 0.891 (0.001) & 0.866 (0.001) & 0.842 (0.002) &  \\
 & TSFresh-771 + WS-24 + TDA-90 & 0.936 (0.003) & 0.912 (0.001) & 0.887 (0.002) & 0.866 (0.002) &  \\
 & $\Delta$ H12 & +0.011 (0.003)$^{*}$ & +0.020 (0.001)$^{**}$ & +0.022 (0.002)$^{**}$ & +0.024 (0.002)$^{**}$ & +0.013 (0.003)$^{*}$ \\
 & TSFresh-771 + WS-48 & 0.931 (0.003) & 0.902 (0.001) & 0.875 (0.002) & 0.852 (0.003) &  \\
 & TSFresh-771 + WS-48 + TDA-90 & 0.938 (0.003) & 0.915 (0.001) & 0.890 (0.001) & 0.868 (0.002) &  \\
 & $\Delta$ H12$'$ & +0.007 (0.001)$^{**}$ & +0.013 (0.001)$^{**}$ & +0.015 (0.002)$^{**}$ & +0.016 (0.002)$^{**}$ & +0.009 (0.001)$^{**}$ \\
\addlinespace
HGB & TSFresh-771 + WS-24 & 0.947 (0.002) & 0.916 (0.001) & 0.890 (0.001) & 0.865 (0.003) &  \\
 & TSFresh-771 + WS-24 + TDA-90 & 0.958 (0.001) & 0.930 (0.001) & 0.903 (0.002) & 0.876 (0.001) &  \\
 & $\Delta$ H12 & +0.011 (0.002)$^{**}$ & +0.014 (0.002)$^{**}$ & +0.013 (0.001)$^{**}$ & +0.012 (0.003)$^{*}$ & +0.001 (0.002) \\
 & TSFresh-771 + WS-48 & 0.954 (0.003) & 0.924 (0.001) & 0.896 (0.001) & 0.870 (0.003) &  \\
 & TSFresh-771 + WS-48 + TDA-90 & 0.959 (0.002) & 0.933 (0.001) & 0.905 (0.001) & 0.879 (0.002) &  \\
 & $\Delta$ H12$'$ & +0.006 (0.002)$^{*}$ & +0.009 (0.001)$^{**}$ & +0.010 (0.002)$^{**}$ & +0.008 (0.002)$^{*}$ & +0.003 (0.003) \\
\addlinespace
\midrule
\multicolumn{7}{l}{\emph{ROC AUC}} \\
LR & TSFresh-771 + WS-24 & 0.975 (0.001) & 0.948 (0.001) & 0.928 (0.001) & 0.909 (0.002) &  \\
 & TSFresh-771 + WS-24 + TDA-90 & 0.981 (0.001) & 0.963 (0.001) & 0.946 (0.001) & 0.929 (0.002) &  \\
 & $\Delta$ H12 & +0.007 (0.001)$^{**}$ & +0.015 ($<$0.001)$^{**}$ & +0.018 (0.001)$^{**}$ & +0.020 (0.001)$^{**}$ & +0.013 (0.001)$^{**}$ \\
 & TSFresh-771 + WS-48 & 0.977 (0.001) & 0.956 (0.001) & 0.936 (0.001) & 0.916 (0.002) &  \\
 & TSFresh-771 + WS-48 + TDA-90 & 0.981 (0.001) & 0.965 (0.001) & 0.948 (0.001) & 0.931 (0.002) &  \\
 & $\Delta$ H12$'$ & +0.004 (0.001)$^{**}$ & +0.009 (0.001)$^{**}$ & +0.012 (0.001)$^{**}$ & +0.014 (0.001)$^{**}$ & +0.010 (0.001)$^{**}$ \\
\addlinespace
HGB & TSFresh-771 + WS-24 & 0.985 (0.002) & 0.968 (0.001) & 0.949 (0.001) & 0.928 (0.002) &  \\
 & TSFresh-771 + WS-24 + TDA-90 & 0.990 (0.001) & 0.977 (0.001) & 0.957 (0.001) & 0.939 (0.001) &  \\
 & $\Delta$ H12 & +0.005 (0.001)$^{*}$ & +0.008 (0.001)$^{**}$ & +0.009 (0.001)$^{**}$ & +0.010 (0.001)$^{**}$ & +0.005 (0.002) \\
 & TSFresh-771 + WS-48 & 0.987 (0.002) & 0.974 (0.001) & 0.954 ($<$0.001) & 0.934 (0.002) &  \\
 & TSFresh-771 + WS-48 + TDA-90 & 0.990 (0.001) & 0.979 (0.001) & 0.960 (0.001) & 0.940 (0.002) &  \\
 & $\Delta$ H12$'$ & +0.003 (0.002) & +0.005 (0.001)$^{**}$ & +0.006 (0.001)$^{**}$ & +0.006 (0.001)$^{**}$ & +0.003 (0.002) \\
\addlinespace
\bottomrule
\end{tabular}
\end{adjustbox}
\end{table}

\section{Cost}
\label{app:cost}
For a window of $N = w - 2 = 98$ points, Rips persistence needs $O(N^2)$ distances; $H_0$
reduces to a minimum spanning tree, and for $H_1$ the filtration has up to $O(N^3)$ triangles,
whose boundary matrix Ripser reduces without storing it \citep{bauer2021ripser}; the number of
simplices bounds the size of this reduction, not its cost, which is cubic in that size in the
worst case \citep{edelsbrunner2010computational}. For a series of
length $n$, the sublevel diagram and the TDA-90 features of Section~\ref{sec:features-tda} need
$O(n \log n)$ operations. Table~\ref{tab:cost} gives the wall times.

\begin{table}[t]
\centering
\footnotesize
\caption{Computational cost of the main sample (36\,000 series of length 500) on a university high-performance computing cluster. Extraction: wall time of feature extraction per feature family, summed over the six generation parts, each part on 32 cores of an AMD EPYC 7763 node; WS-24 is a subset of WS-48 and is extracted with it. Detectors: wall time of fitting and scoring the eight detectors, summed over the five folds, each fold on 16 cores of an AMD EPYC 7H12 node (231 of the 235 fold units; the other 4 ran on EPYC 7763 nodes). Logistic regression includes the inner search over $C$; the top-100 sets include the mutual-information selection. The combined sets reuse the extracted features.}
\label{tab:cost}
\begin{tabular}{l l r r}
\toprule
Feature set & Classifier & Extraction (min) & Detectors (min) \\
\midrule
TDA-90 & LR & 1.5 & 1.5 \\
TDA-90 & HGB &  & 1.1 \\
TSFresh-771 & LR & 11.6 & 24.6 \\
TSFresh-771 & HGB &  & 9.4 \\
catch22 & LR & 0.5 & 0.5 \\
catch22 & HGB &  & 0.4 \\
MiniRocket & ridge &  & 325.7 \\
WS-24 & LR &  & 0.5 \\
WS-24 & HGB &  & 0.5 \\
WS-48 & LR & 0.1 & 0.8 \\
WS-48 & HGB &  & 0.8 \\
TSFresh-771 + TDA-90 & LR &  & 27.9 \\
TSFresh-771 + TDA-90 & HGB &  & 10.7 \\
TSFresh-771 + WS-24 + TDA-90 & LR &  & 30.1 \\
TSFresh-771 + WS-24 + TDA-90 & HGB &  & 10.5 \\
TSFresh-771 + WS-48 + TDA-90 & LR &  & 27.6 \\
TSFresh-771 + WS-48 + TDA-90 & HGB &  & 11.2 \\
union top-100 & LR &  & 6.9 \\
union top-100 & HGB &  & 15.3 \\
\bottomrule
\end{tabular}
\end{table}

\section{Classical tests}
\label{app:tests}
\begin{table}[!htb]
\centering
\footnotesize
\caption{Classical tests used as an exploratory reference, one per cause. Each is applied to the
standardized series in one fixed specification, and the cause is flagged at the 5\,\% level.
AR(5) residuals: residuals of a least-squares autoregression of order~5 with a constant;
AIC: Akaike information criterion; LM: Lagrange multiplier; NW: Newey--West long-run
variance with five lags. Collective anomalies have no standard
single test.}
\label{tab:tests-def}
\setlength{\tabcolsep}{4pt}
\begin{tabular}{l >{\raggedright\arraybackslash}p{0.40\textwidth} >{\raggedright\arraybackslash}p{0.17\textwidth} >{\raggedright\arraybackslash}p{0.13\textwidth} >{\raggedright\arraybackslash}p{0.13\textwidth}}
\toprule
Cause & Test & Null hypothesis & Cause flagged when & Null distribution \\
\midrule
S & augmented Dickey--Fuller (ADF), constant, lags by AIC \citep{dickey1979distribution,said1984testing} & unit root & null not rejected & Dickey--Fuller \\
V & ARCH-LM, 5 lags, on AR(5) residuals \citep{engle1982autoregressive} & no ARCH effect & null rejected & $\chi^2_5$ \\
T & slope of $\mathbf{z}$ on $t$, NW Wald test \citep{newey1987simple} & zero slope & null rejected & $\chi^2_1$ \\
R & sup-LM statistic~\eqref{eq:suplm} \citep{andrews1993tests} & no change of slope & null rejected & simulated \\
M & cumulative sum $\mathrm{CS}_M$~\eqref{eq:cusum} \citep{ploberger1992cusum} & constant mean & null rejected & Kolmogorov \\
Q & cumulative sum of squares $\mathrm{CS}_Q$~\eqref{eq:cusum} \citep{inclan1994use} & constant variance & null rejected & Kolmogorov \\
P & Grubbs, on AR(5) residuals \citep{grubbs1950sample} & no outlier & null rejected & Bonferroni $t$ \\
C & --- & & & \\
\bottomrule
\end{tabular}
\end{table}
Table~\ref{tab:tests-def} lists the tests.
Textbook treatments are given by \citet{tsay2010analysis} and \citet{choi2015almost} for the unit-root
and ARCH tests and by \citet{aue2013structural} for tests for structural breaks. Where a test
needs residuals free of serial dependence, these are the residuals $\hat e_t$ of a
least-squares autoregression of order~5 with a constant; long-run variances $\hat\omega^2$ are
Newey--West estimates with Bartlett weights and $\lfloor 4 (n/100)^{2/9} \rfloor = 5$ lags
\citep{newey1987simple}.

For a change of slope, let $\tilde g_{\theta}$ be the regressor $(t - \theta)_+$ residualized
on $(1, t)$ and $\hat u_t$ the residuals of $\mathbf{z}$ on $(1, t)$. The supremum Lagrange
multiplier (sup-LM) statistic is
\begin{equation}
  \mathrm{LM}^* = \sup_{\theta \in [0.15n,\, 0.85n]}
  \frac{\bigl(\sum_t \tilde g_{\theta, t}\, \hat u_t\bigr)^2}{n\, \hat\omega_\theta^2},
  \label{eq:suplm}
\end{equation}
where $\hat\omega_\theta^2$ is the long-run variance of $\tilde g_{\theta, t} \hat u_t$
\citep{andrews1993tests}. Its null distribution depends on the regressor, so the 5\,\% critical
value is simulated as the 95th percentile of $\mathrm{LM}^*$ over 5{,}000 series of
independent standard normal noise. For a mean shift and a variance shift, cumulative sums
(CUSUM) are scaled by a long-run standard deviation,
\begin{equation}
  \begin{aligned}
  \mathrm{CS}_M &= \max_k \frac{\bigl|\sum_{t \le k} (z_t - \bar z)\bigr|}{\hat\omega \sqrt{n}},\\
  \mathrm{CS}_Q &= \max_k \frac{\bigl|\sum_{t \le k} (s_t - \bar s)\bigr|}{\hat\omega_2 \sqrt{n_e}},
  \end{aligned}
  \label{eq:cusum}
\end{equation}
where $s_t = \hat e_t^2$ are the squared residuals, $\bar s$ their mean, $n_e$ their number,
and $\hat\omega_2^2$ their long-run variance; both are compared with the distribution of the supremum of the absolute value of a
Brownian bridge \citep{ploberger1992cusum,inclan1994use}. The long-run standard deviation
replaces the standard deviation of the ordinary least-squares CUSUM test, which assumes
independent errors, because the series are serially dependent.

The tests are implemented in Python~3.11: the augmented Dickey--Fuller and ARCH-LM tests with
statsmodels~0.15.0, the other statistics from the formulas above. Every reported number comes from this implementation.

To verify the implementation, we independently recomputed each test statistic in
R~4.4.3 using a separate development sample of 36{,}000 series. The
decisions agree for all series for the ARCH-LM, slope, CUSUM, and CUSUM-of-squares
tests, for 99.9\,\% of the series for the sup-LM test, whose critical value was simulated
independently in the two implementations, and for 98.6\,\% for the augmented Dickey--Fuller
test, whose lag order the two implementations select differently; the balanced accuracy of S
then differs by at most 0.002 at any level. The critical value of Grubbs' test, from the
Bonferroni $t$ bound, rejects 5.1\,\% of independent normal samples of length 495 at the
5\,\% level.

Table~\ref{tab:tests} compares the tests with the learned detectors cause by cause, on the seed-42 sample.

\begin{table}[t]
\centering
\small
\caption{Exploratory. Classical tests (one fixed specification per cause, 5\,\% level) and learned detectors (gradient boosting) on the seed-42 sample: balanced accuracy with one cause (L1) and with four (L4), mean over five folds. Last rows: mean of the seven causes with a test, in balanced accuracy and in AUC (tests ranked by their statistic). Stationary series flagged by none of the seven tests: 0.714. Tests: Section~\ref{sec:protocol-tests} and Table~\ref{tab:tests-def}.}
\label{tab:tests}
\begin{adjustbox}{max width=\textwidth}
\begin{tabular}{l l cc cc cc cc}
\toprule
& & \multicolumn{2}{c}{Tests} & \multicolumn{2}{c}{TDA-90} & \multicolumn{2}{c}{TSFresh-771} & \multicolumn{2}{c}{\shortstack{TSFresh-771\\+ TDA-90}} \\
\cmidrule(lr){3-4} \cmidrule(lr){5-6} \cmidrule(lr){7-8} \cmidrule(l){9-10}
Cause & Test & L1 & L4 & L1 & L4 & L1 & L4 & L1 & L4 \\
\midrule
S stochastic trend & ADF & 0.748 & 0.495 & 0.972 & 0.909 & 0.986 & 0.950 & 0.987 & 0.953 \\
V volatility & ARCH-LM & 0.759 & 0.545 & 0.857 & 0.802 & 0.778 & 0.761 & 0.861 & 0.803 \\
T linear trend & slope & 0.794 & 0.503 & 0.942 & 0.686 & 0.985 & 0.715 & 0.987 & 0.716 \\
R trend shift & sup-LM & 0.794 & 0.497 & 0.880 & 0.730 & 0.963 & 0.712 & 0.963 & 0.726 \\
M mean shift & CS$_M$ & 0.738 & 0.502 & 0.957 & 0.902 & 0.990 & 0.899 & 0.990 & 0.923 \\
Q variance shift & CS$_Q$ & 0.977 & 0.656 & 1.000 & 0.992 & 0.996 & 0.987 & 0.999 & 0.996 \\
P point anomaly & Grubbs & 0.796 & 0.531 & 0.942 & 0.937 & 0.978 & 0.988 & 0.978 & 0.988 \\
C collective anomaly & --- & --- & --- & 0.751 & 0.847 & 0.858 & 0.869 & 0.887 & 0.876 \\
\midrule
\multicolumn{2}{l}{Mean of seven, balanced accuracy} & 0.801 & 0.533 & 0.936 & 0.851 & 0.954 & 0.859 & 0.966 & 0.872 \\
\multicolumn{2}{l}{Mean of seven, AUC} & 0.909 & 0.646 & 0.982 & 0.919 & 0.982 & 0.924 & 0.990 & 0.936 \\
\bottomrule
\end{tabular}
\end{adjustbox}
\end{table}

\begin{table}[t]
\centering
\small
\caption{Exploratory. Proportion of the 500 series in each single-cause class and in the stationary class of the seed-42 sample flagged by each classical test at the 5\,\% level. Diagonal cells (bold): the power of a test against its own cause; other cells: its response to causes it does not target. For ADF, a series is flagged when the unit-root null is not rejected, so its stationary-row value is not a size. Trend-shift series contain a linear trend by construction.}
\label{tab:tests-cross}
\begin{adjustbox}{max width=\textwidth}
\begin{tabular}{l ccccccc}
\toprule
& \multicolumn{7}{c}{Test (cause it targets)} \\ \cmidrule(l){2-8}
Class & \shortstack{ADF\\(S)} & \shortstack{ARCH-LM\\(V)} & \shortstack{slope\\(T)} & \shortstack{sup-LM\\(R)} & \shortstack{CS$_M$\\(M)} & \shortstack{CS$_Q$\\(Q)} & \shortstack{Grubbs\\(P)} \\
\midrule
Stationary & 0.02 & 0.07 & 0.10 & 0.11 & 0.10 & 0.04 & 0.04 \\
\addlinespace
S stochastic trend & \textbf{0.94} & 0.05 & 0.87 & 0.97 & 0.99 & 0.04 & 0.06 \\
V volatility & 0.03 & \textbf{0.94} & 0.09 & 0.09 & 0.10 & 0.14 & 0.67 \\
T linear trend & 0.99 & 0.10 & \textbf{1.00} & 0.08 & 1.00 & 0.05 & 0.05 \\
R trend shift & 0.97 & 0.07 & 0.61 & \textbf{1.00} & 1.00 & 0.03 & 0.05 \\
M mean shift & 0.98 & 0.66 & 1.00 & 0.99 & \textbf{1.00} & 0.00 & 0.81 \\
Q variance shift & 0.02 & 1.00 & 0.10 & 0.09 & 0.15 & \textbf{1.00} & 0.77 \\
P point anomaly & 0.01 & 0.68 & 0.08 & 0.09 & 0.09 & 0.01 & \textbf{0.99} \\
C collective anomaly & 0.12 & 0.42 & 0.12 & 0.57 & 0.32 & 0.05 & 0.36 \\
\bottomrule
\end{tabular}
\end{adjustbox}
\end{table}

Among the single-cause classes (Table~\ref{tab:tests-cross}), each test detected its own
cause, and most also responded to causes they do not target. Some of these responses are
correct rejections of a null hypothesis that the other cause also violates: a linear trend
or a trend shift does not have a constant mean, so the CUSUM test for a mean shift rejected
under both, and the slope test responded to trend shifts, which contain a linear trend by
construction (Section~\ref{sec:data-causes}). Others occur where neither the null nor the alternative of a
test holds: with a constant only, the augmented Dickey--Fuller test did not reject a unit root
for most series with a linear trend, a trend shift, or a mean shift. Under a random walk, which
lies outside the assumptions of their null distributions, the slope, slope-change, and CUSUM
tests rejected for most series. Grubbs' test responded to volatility and to both kinds of
shift. The variance-shift test was the most specific. On the stationary class, the slope, slope-change, and CUSUM tests rejected 10--11\,\% of the
series, more than the nominal 5\,\%.

\section{Block ablation and single features (exploratory)}
\label{app:ablation}

Table~\ref{tab:ablation-full} reports the ablation in Section~\ref{sec:res-ablation} for the
eight-detector mean at levels~1 and~4 and for each detector at level~4. Table~\ref{tab:single-auc} gives, for each detector, the
single feature of TDA-90 and of TSFresh-771 that best separates its positive and negative series
at level~4; no model is fitted, so these values describe single features and are not estimates
of a detector's accuracy.

\begin{table}[t]
\centering
\fontsize{9}{9.5}\selectfont
\setlength{\tabcolsep}{3pt}
\caption{Changes in balanced accuracy after adding or removing a block
(Table~\ref{tab:ablation}). The first two columns of estimates give eight-detector means.
Individual detectors refer to level~4. A displayed zero may reflect rounding.
Stars denote unadjusted five-fold Nadeau--Bengio tests ($^{*}p<0.05$, $^{**}p<0.01$).
The lower panel gives corrected standard errors for the main sample. Table~\ref{tab:ablation}
reports those for the level~4 means.}
\label{tab:ablation-full}
\begin{adjustbox}{max width=\textwidth}
\begin{tabular}{l cc cccccccc}
\toprule
Block & Mean L1 & Mean L4 & S & V & T & R & M & Q & P & C \\
\midrule
\multicolumn{11}{l}{\emph{Main, LR}} \\
B1 add & +0.008$^{*}$ & +0.017$^{**}$ & +0.004 & +0.062$^{**}$ & 0.000 & +0.019$^{*}$ & +0.025$^{*}$ & +0.010$^{*}$ & 0.000 & +0.013 \\
B1 out & $-$0.003 & $-$0.008$^{*}$ & $-$0.002 & $-$0.020$^{**}$ & +0.001 & $-$0.017 & $-$0.021$^{*}$ & $-$0.001 & +0.001 & $-$0.007 \\
B2 add & +0.005 & +0.008$^{**}$ & +0.002 & +0.034$^{**}$ & +0.006 & +0.009 & +0.005 & +0.006 & +0.002$^{*}$ & +0.004 \\
B2 out & 0.000 & $-$0.001 & +0.003 & $-$0.004 & $-$0.001 & $-$0.003 & $-$0.001 & $-$0.002 & +0.001 & 0.000 \\
B3 add & +0.004 & +0.010$^{**}$ & 0.000 & +0.044$^{**}$ & +0.003 & +0.007 & +0.010$^{**}$ & +0.013$^{*}$ & 0.000 & +0.005 \\
B3 out & $-$0.001 & $-$0.001 & +0.001 & $-$0.006 & +0.001 & $-$0.005 & 0.000 & 0.000 & +0.001 & 0.000 \\
B4 add & +0.002 & +0.008$^{**}$ & 0.000 & +0.031$^{**}$ & +0.002 & +0.005 & +0.011$^{*}$ & +0.018$^{**}$ & 0.000 & $-$0.001 \\
B4 out & $-$0.001 & $-$0.002 & $-$0.001 & $-$0.011 & +0.002 & 0.000 & $-$0.004 & $-$0.003 & 0.000 & +0.002 \\
B5 add & 0.000 & +0.001 & $-$0.001 & +0.001 & $-$0.006 & +0.004 & +0.005$^{*}$ & +0.003 & +0.001 & +0.001 \\
B5 out & 0.000 & 0.000 & +0.006$^{*}$ & $-$0.002 & $-$0.001 & $-$0.003 & 0.000 & $-$0.001 & 0.000 & 0.000 \\
\addlinespace
\multicolumn{11}{l}{\emph{Main, HGB}} \\
B1 add & +0.006$^{*}$ & +0.006 & 0.000 & +0.007 & +0.004 & +0.012 & +0.024$^{**}$ & +0.002 & $-$0.001 & $-$0.001 \\
B1 out & $-$0.003 & $-$0.003 & $-$0.001 & +0.004 & $-$0.001 & $-$0.014 & $-$0.015 & +0.001 & +0.002 & +0.002 \\
B2 add & +0.007$^{**}$ & +0.003 & $-$0.002 & +0.021 & $-$0.003 & +0.006 & +0.008$^{*}$ & 0.000 & 0.000 & $-$0.004 \\
B2 out & $-$0.004 & $-$0.002 & +0.001 & $-$0.011$^{*}$ & $-$0.004 & $-$0.006 & +0.003 & +0.001 & +0.002 & +0.002 \\
B3 add & 0.000 & +0.004 & 0.000 & +0.026 & $-$0.001 & $-$0.002 & +0.006 & +0.004 & $-$0.001 & $-$0.001 \\
B3 out & $-$0.002$^{*}$ & 0.000 & 0.000 & +0.001 & $-$0.002 & $-$0.006 & +0.001 & 0.000 & +0.001 & +0.006 \\
B4 add & +0.001 & +0.002 & $-$0.004 & +0.024$^{**}$ & $-$0.002 & +0.001 & +0.002 & +0.002 & $-$0.001 & $-$0.004 \\
B4 out & $-$0.001 & $-$0.001 & 0.000 & $-$0.013 & $-$0.001 & +0.006 & +0.001 & 0.000 & +0.001 & $-$0.001 \\
B5 add & 0.000 & 0.000 & 0.000 & +0.002 & $-$0.005 & $-$0.003 & +0.003 & 0.000 & +0.001 & $-$0.001 \\
B5 out & $-$0.002 & 0.000 & +0.001 & +0.003 & $-$0.003 & $-$0.005 & +0.002 & 0.000 & 0.000 & +0.002 \\
\addlinespace
\midrule
\multicolumn{11}{l}{\emph{Seed 42, LR}} \\
B1 add & +0.011$^{**}$ & +0.017$^{**}$ & +0.003 & +0.061$^{**}$ & +0.001 & +0.012 & +0.029$^{**}$ & +0.007 & +0.004 & +0.017$^{*}$ \\
B1 out & $-$0.007$^{*}$ & $-$0.008$^{**}$ & +0.003 & $-$0.021$^{*}$ & $-$0.002 & $-$0.005 & $-$0.024$^{*}$ & 0.000 & $-$0.003 & $-$0.011$^{*}$ \\
B2 add & +0.005$^{**}$ & +0.009$^{*}$ & +0.001 & +0.036$^{**}$ & +0.008 & +0.008 & +0.007$^{*}$ & +0.006 & +0.002 & +0.008$^{*}$ \\
B2 out & 0.000 & $-$0.001 & +0.001 & $-$0.005$^{*}$ & $-$0.003 & $-$0.001 & $-$0.001 & $-$0.001 & $-$0.001 & +0.002 \\
B3 add & +0.005 & +0.008$^{**}$ & $-$0.001 & +0.031$^{**}$ & +0.007 & +0.004 & +0.007$^{*}$ & +0.013$^{**}$ & +0.002 & +0.002 \\
B3 out & $-$0.003 & $-$0.001 & $-$0.001 & $-$0.005 & $-$0.005 & +0.007 & +0.001 & $-$0.001 & 0.000 & 0.000 \\
B4 add & +0.003$^{**}$ & +0.006$^{*}$ & +0.002 & +0.016$^{**}$ & +0.003 & +0.002 & +0.007 & +0.016$^{**}$ & +0.003 & +0.002 \\
B4 out & $-$0.001 & $-$0.002 & +0.001 & $-$0.008 & $-$0.005 & +0.001 & $-$0.002 & $-$0.003$^{*}$ & $-$0.001 & 0.000 \\
B5 add & 0.000 & +0.002 & $-$0.004 & $-$0.005 & 0.000 & +0.005 & +0.012 & +0.003 & +0.001 & +0.002 \\
B5 out & $-$0.001 & $-$0.001 & +0.002 & $-$0.002 & $-$0.002 & +0.004 & $-$0.004$^{**}$ & $-$0.001 & $-$0.001 & $-$0.002 \\
\addlinespace
\multicolumn{11}{l}{\emph{Seed 42, HGB}} \\
B1 add & +0.006$^{*}$ & +0.005$^{*}$ & $-$0.002 & +0.011 & $-$0.009$^{**}$ & +0.014 & +0.023$^{*}$ & 0.000 & $-$0.001 & +0.004 \\
B1 out & $-$0.003$^{*}$ & $-$0.005 & 0.000 & 0.000 & 0.000 & $-$0.020 & $-$0.021$^{*}$ & +0.001 & +0.001 & +0.002 \\
B2 add & +0.009$^{*}$ & +0.004$^{*}$ & $-$0.001 & +0.026$^{*}$ & $-$0.003 & +0.006 & +0.001 & $-$0.002 & $-$0.001 & +0.005 \\
B2 out & $-$0.003 & 0.000 & $-$0.003 & $-$0.004 & +0.001 & +0.005 & 0.000 & 0.000 & +0.001 & 0.000 \\
B3 add & +0.002 & +0.002$^{**}$ & +0.001 & +0.024 & $-$0.009 & $-$0.003 & +0.001 & +0.003 & 0.000 & +0.002 \\
B3 out & 0.000 & $-$0.001 & 0.000 & $-$0.004 & +0.002 & $-$0.006 & $-$0.003 & $-$0.001 & +0.001 & +0.003 \\
B4 add & +0.001 & +0.001 & +0.003 & +0.010 & $-$0.003 & $-$0.004 & +0.001 & +0.002 & $-$0.001 & +0.003 \\
B4 out & $-$0.001 & $-$0.001 & $-$0.002 & $-$0.010 & +0.003 & 0.000 & $-$0.002 & 0.000 & +0.001 & +0.003 \\
B5 add & +0.001 & 0.000 & 0.000 & $-$0.002 & $-$0.004 & +0.001 & +0.004 & 0.000 & +0.001 & +0.002 \\
B5 out & $-$0.001 & +0.001 & +0.002 & +0.002 & +0.007 & $-$0.003 & $-$0.001 & +0.001 & 0.000 & +0.002 \\
\addlinespace
\bottomrule
\end{tabular}
\end{adjustbox}
\par\medskip
\begin{adjustbox}{max width=\textwidth}
\begin{tabular}{@{}lcccccc@{}}
\toprule
& \multicolumn{3}{c}{Main, LR} & \multicolumn{3}{c}{Main, HGB} \\
\cmidrule(lr){2-4}\cmidrule(l){5-7}
Standard errors & Mean L1 & V L4 & M L4 & Mean L1 & V L4 & M L4 \\
\midrule
B1 add & 0.003 & 0.009 & 0.007 & 0.001 & 0.006 & 0.004 \\
B1 out & 0.001 & 0.004 & 0.005 & 0.002 & 0.007 & 0.010 \\
B2 add & 0.003 & 0.004 & 0.003 & 0.001 & 0.009 & 0.002 \\
B2 out & 0.001 & 0.007 & 0.002 & 0.001 & 0.004 & 0.002 \\
B3 add & 0.002 & 0.008 & 0.001 & 0.002 & 0.010 & 0.004 \\
B3 out & 0.001 & 0.004 & 0.002 & 0.001 & 0.006 & 0.004 \\
B4 add & 0.002 & 0.003 & 0.004 & 0.001 & 0.002 & 0.005 \\
B4 out & 0.002 & 0.005 & 0.002 & 0.001 & 0.007 & 0.004 \\
B5 add & 0.002 & 0.002 & 0.002 & 0.001 & 0.005 & 0.002 \\
B5 out & 0.001 & 0.005 & 0.003 & 0.002 & 0.006 & 0.002 \\
\bottomrule
\end{tabular}
\end{adjustbox}
\end{table}
\begin{table}[t]
\centering
\footnotesize
\setlength{\tabcolsep}{3pt}
\caption{Exploratory. The single most separating feature of TDA-90 and of TSFresh-771 for each detector, by direction-free ROC AUC ($\max(\mathrm{AUC}, 1 - \mathrm{AUC})$) among the series of level~4 of the seed-42 sample; no model is fitted. SD and mean summarize windows. SE denotes standard error. The best single feature is not an estimate of a detector's accuracy.}
\label{tab:single-auc}
\begin{adjustbox}{max width=\textwidth}
\begin{tabular}{l l c l c}
\toprule
Detector & Best TDA-90 feature & AUC & Best TSFresh-771 feature & AUC \\
\midrule
S & Whole-series sublevel entropy & 0.887 & Peaks (5) & 0.924 \\
V & Rips $H_0$ entropy, SD & 0.715 & Lempel--Ziv complexity (100 bins) & 0.722 \\
T & Rips $H_1$ entropy, mean & 0.705 & Peaks (1) & 0.685 \\
R & Rips $H_0$ Carlsson $f_4$, SD & 0.674 & Benford correlation & 0.708 \\
M & Sublevel lifetime 0.9-quantile, SD & 0.670 & Fraction beyond 1.5 SD & 0.717 \\
Q & Rips $H_0$ Wasserstein-1, SD & 0.843 & Lempel--Ziv complexity (100 bins) & 0.857 \\
P & Rips $H_0$ bottleneck, SD & 0.924 & Absolute maximum & 0.910 \\
C & Rips $H_0$ bottleneck, SD & 0.889 & Slope SE of 5-point block variances & 0.831 \\
\bottomrule
\end{tabular}
\end{adjustbox}
\end{table}

\section{Further exploratory results}
\label{app:further}

Table~\ref{tab:visibility} describes how visible the anomalies of the main sample are and how
often the detectors find them; Table~\ref{tab:setlevel-full} gives the set-level measures for
the three feature sets and complements Tables~\ref{tab:setlevel} and~\ref{tab:calib}. Table~\ref{tab:position-full} gives the event-position test per
detector. Table~\ref{tab:replication-full} reports balanced accuracy by level in the independent sample.

\begin{table}[t]
\centering
\scriptsize
\setlength{\tabcolsep}{3pt}
\caption{Exploratory. Visibility of anomalies in the main sample and the sensitivity of the TSFresh-771 + TDA-90 detectors under gradient boosting. Point anomalies: visible when the anomaly's first difference (robust $z$) is larger than every other; level-dominant when the anomaly is the largest deviation from the median. Collective anomalies: $z_C$ = difference between the segment mean and the mean of the two neighboring windows of the same length, divided by a robust noise scale ($1.4826\,$MAD of the first differences$/\sqrt2$). Specificity: on the series of the level without the cause.}
\label{tab:visibility}
\begin{tabular}{l cccc}
\toprule
& L1 & L2 & L3 & L4 \\
\midrule
\multicolumn{5}{l}{\emph{Point anomaly (P)}} \\
Share visible & 0.870 & 0.925 & 0.938 & 0.929 \\
Share level-dominant & 1.000 & 0.991 & 0.961 & 0.946 \\
Sensitivity, visible & 0.966 & 0.985 & 0.994 & 0.991 \\
Sensitivity, not visible & 0.815 & 0.906 & 0.883 & 0.920 \\
Specificity & 0.987 & 0.990 & 0.994 & 0.995 \\
\addlinespace
\multicolumn{5}{l}{\emph{Collective anomaly (C)}} \\
Median $z_C$ & 2.01 & 2.68 & 4.51 & 7.15 \\
Sensitivity & 0.962 & 0.880 & 0.854 & 0.860 \\
Sensitivity, $z_C < 2$ & 0.955 & 0.773 & 0.741 & 0.739 \\
Specificity & 0.808 & 0.686 & 0.732 & 0.880 \\
\bottomrule
\end{tabular}
\end{table}
\begin{table}[t]
\centering
\scriptsize
\setlength{\tabcolsep}{3pt}
\caption{Set-level results in the main sample (exploratory). Panel (a) compares the
direct and constrained rules at level~4, with stationary false alarms and overall Brier
scores and ECE. Panel (b) gives Hamming accuracy for TSFresh + TDA, the fraction of
correct decisions across eight labels. All covers levels 0--5. Panels (c) and (d) use
the direct rule. Alarms refer to level~0, micro-recall and exact match to levels~1--4.
Specificity targets apply to individual detectors. In (d), changes are relative to the raw
0.5 rule in Table~\ref{tab:calib}. Parentheses give corrected standard errors (Nadeau--Bengio test, five folds). $^{*}p<0.05$, $^{**}p<0.01$.}
\label{tab:setlevel-full}
\begin{adjustbox}{max width=\textwidth}
\begin{tabular}{ll cc cc cc cc}
\toprule
\multicolumn{10}{l}{\emph{(a) Set-level performance and calibration}} \\
& & \multicolumn{2}{c}{Exact L4} & \multicolumn{2}{c}{Micro-F1 L4} & \multicolumn{2}{c}{False alarm} & & \\
\cmidrule(lr){3-4} \cmidrule(lr){5-6} \cmidrule(lr){7-8}
Set & Clf. & Direct & Constr. & Direct & Constr. & Direct & Constr. & Brier & ECE \\
\midrule
TSFresh-771 & LR & 0.281 & 0.318 & 0.847 & 0.850 & 0.416 & 0.416 & 0.089 & 0.047 \\
 & HGB & 0.373 & 0.405 & 0.877 & 0.879 & 0.248 & 0.248 & 0.067 & 0.033 \\
TDA-90 & LR & 0.270 & 0.323 & 0.839 & 0.843 & 0.696 & 0.696 & 0.103 & 0.062 \\
 & HGB & 0.308 & 0.347 & 0.857 & 0.857 & 0.356 & 0.356 & 0.083 & 0.047 \\
TSFresh-771 + TDA-90 & LR & 0.353 & 0.390 & 0.874 & 0.877 & 0.302 & 0.302 & 0.073 & 0.038 \\
 & HGB & 0.400 & 0.433 & 0.888 & 0.889 & 0.236 & 0.236 & 0.059 & 0.030 \\
\bottomrule
\end{tabular}
\end{adjustbox}\par\medskip
\begin{adjustbox}{max width=\textwidth}
\begin{tabular}{@{}lcccc@{}}
\toprule
\multicolumn{5}{l}{\emph{(b) Hamming accuracy, TSFresh + TDA}} \\
& \multicolumn{2}{c}{HGB} & \multicolumn{2}{c}{LR} \\
\cmidrule(lr){2-3}\cmidrule(l){4-5}
Level & Direct & Constrained & Direct & Constrained \\
\midrule
1 & 0.948 & 0.949 & 0.920 & 0.922 \\
2 & 0.922 & 0.924 & 0.899 & 0.903 \\
3 & 0.902 & 0.905 & 0.884 & 0.888 \\
4 & 0.891 & 0.893 & 0.876 & 0.881 \\
All & 0.912 & 0.914 & 0.892 & 0.896 \\
\bottomrule
\end{tabular}
\end{adjustbox}\par\medskip
\begin{adjustbox}{max width=\textwidth}
\begin{tabular}{@{}llcccccc@{}}
\toprule
\multicolumn{8}{l}{\emph{(c) Individual feature sets}} \\
& & \multicolumn{3}{c}{LR} & \multicolumn{3}{c}{HGB} \\
\cmidrule(lr){3-5}\cmidrule(l){6-8}
Set & Rule & Alarm & Recall & Exact & Alarm & Recall & Exact \\
\midrule
TSFresh-771 & Raw, 0.5 & 0.416 & 0.872 & 0.335 & 0.248 & 0.900 & 0.445 \\
 & Isotonic, 0.5 & 0.238 & 0.782 & 0.369 & 0.186 & 0.832 & 0.480 \\
 & Platt, 0.5 & 0.238 & 0.785 & 0.368 & 0.206 & 0.851 & 0.478 \\
 & Recall matched & 0.708 & 0.869 & 0.213 & 0.522 & 0.899 & 0.281 \\
 & Spec. 0.90 & 0.396 & 0.766 & 0.331 & 0.370 & 0.837 & 0.388 \\
 & Spec. 0.95 & 0.252 & 0.696 & 0.343 & 0.198 & 0.777 & 0.438 \\
 & Spec. 0.99 & 0.040 & 0.555 & 0.268 & 0.056 & 0.662 & 0.378 \\
\midrule
TDA-90 & Raw, 0.5 & 0.696 & 0.857 & 0.264 & 0.356 & 0.871 & 0.365 \\
 & Isotonic, 0.5 & 0.306 & 0.751 & 0.321 & 0.222 & 0.792 & 0.407 \\
 & Platt, 0.5 & 0.286 & 0.754 & 0.321 & 0.248 & 0.808 & 0.407 \\
 & Recall matched & 0.640 & 0.857 & 0.183 & 0.488 & 0.869 & 0.242 \\
 & Spec. 0.90 & 0.320 & 0.752 & 0.284 & 0.256 & 0.808 & 0.351 \\
 & Spec. 0.95 & 0.172 & 0.666 & 0.286 & 0.156 & 0.735 & 0.374 \\
 & Spec. 0.99 & 0.030 & 0.491 & 0.197 & 0.052 & 0.583 & 0.282 \\
\bottomrule
\end{tabular}
\end{adjustbox}\par\medskip
\begin{adjustbox}{max width=\textwidth}
\begin{tabular}{@{}llcccccc@{}}
\toprule
\multicolumn{8}{l}{\emph{(d) Fixed specificity targets, TSFresh + TDA}} \\
& & \multicolumn{3}{c}{Value} & \multicolumn{3}{c}{Change from raw, 0.5} \\
\cmidrule(lr){3-5}\cmidrule(l){6-8}
Clf. & Target & Alarm & Recall & Exact & Alarm & Recall & Exact \\
\midrule
HGB & 0.90 & 0.316 & 0.878 & 0.421 & +0.080 (0.022)$^{*}$ & $-$0.028 (0.001)$^{**}$ & $-$0.078 (0.008)$^{**}$ \\
 & 0.95 & 0.190 & 0.825 & 0.490 & $-$0.046 (0.039) & $-$0.081 (0.001)$^{**}$ & $-$0.009 (0.006) \\
 & 0.99 & 0.048 & 0.711 & 0.432 & $-$0.188 (0.043)$^{*}$ & $-$0.195 (0.001)$^{**}$ & $-$0.067 (0.004)$^{**}$ \\
LR & 0.90 & 0.430 & 0.838 & 0.396 & +0.128 (0.038)$^{*}$ & $-$0.055 (0.001)$^{**}$ & $-$0.022 (0.003)$^{**}$ \\
 & 0.95 & 0.228 & 0.772 & 0.422 & $-$0.074 (0.028) & $-$0.121 (0.002)$^{**}$ & +0.004 (0.003) \\
 & 0.99 & 0.070 & 0.633 & 0.339 & $-$0.232 (0.015)$^{**}$ & $-$0.260 (0.001)$^{**}$ & $-$0.079 (0.002)$^{**}$ \\
\bottomrule
\end{tabular}
\end{adjustbox}
\end{table}
\begin{table}[t]
\centering
\scriptsize
\setlength{\tabcolsep}{2.5pt}
\caption{Exploratory. Event position: balanced accuracy at level~4 of detectors fitted on the seed-42 sample (events in the middle) and applied unchanged to three versions of a new sample with events at the beginning [0.1, 0.3), middle [0.4, 0.6) or end [0.7, 0.9) of the length. Detectors S, V and T have no positional event; their positive and negative series can contain other events whose positions change.}
\label{tab:position-full}
\begin{adjustbox}{max width=\textwidth}
\begin{tabular}{ll ccc ccc ccc }
\toprule
& & \multicolumn{3}{c}{TSFresh-771} & \multicolumn{3}{c}{TDA-90} & \multicolumn{3}{c}{TSFresh-771 + TDA-90} \\
\cmidrule(lr){3-5} \cmidrule(lr){6-8} \cmidrule(l){9-11}
Clf. & Detector & Beg. & Mid. & End & Beg. & Mid. & End & Beg. & Mid. & End \\
\midrule
LR & S stochastic trend & 0.704 & 0.925 & 0.662 & 0.911 & 0.894 & 0.847 & 0.757 & 0.933 & 0.740 \\
 & V volatility & 0.597 & 0.710 & 0.614 & 0.736 & 0.773 & 0.727 & 0.730 & 0.788 & 0.717 \\
 & T linear trend & 0.636 & 0.655 & 0.622 & 0.634 & 0.656 & 0.639 & 0.656 & 0.670 & 0.645 \\
 & R trend shift & 0.613 & 0.744 & 0.642 & 0.667 & 0.744 & 0.747 & 0.668 & 0.765 & 0.735 \\
 & M mean shift & 0.539 & 0.858 & 0.580 & 0.715 & 0.859 & 0.832 & 0.658 & 0.899 & 0.815 \\
 & Q variance shift & 0.725 & 0.963 & 0.769 & 0.806 & 0.992 & 0.799 & 0.793 & 0.991 & 0.793 \\
 & P point anomaly & 0.977 & 0.985 & 0.979 & 0.916 & 0.895 & 0.857 & 0.974 & 0.988 & 0.979 \\
 & C collective anomaly & 0.833 & 0.856 & 0.768 & 0.859 & 0.835 & 0.798 & 0.865 & 0.866 & 0.779 \\
 & Mean of eight & 0.703 & 0.837 & 0.704 & 0.781 & 0.831 & 0.781 & 0.763 & 0.863 & 0.776 \\
\midrule
HGB & S stochastic trend & 0.787 & 0.952 & 0.676 & 0.903 & 0.905 & 0.864 & 0.801 & 0.949 & 0.707 \\
 & V volatility & 0.621 & 0.755 & 0.656 & 0.758 & 0.798 & 0.763 & 0.685 & 0.802 & 0.746 \\
 & T linear trend & 0.673 & 0.714 & 0.664 & 0.664 & 0.682 & 0.670 & 0.675 & 0.717 & 0.676 \\
 & R trend shift & 0.611 & 0.737 & 0.615 & 0.679 & 0.754 & 0.725 & 0.657 & 0.747 & 0.663 \\
 & M mean shift & 0.498 & 0.905 & 0.507 & 0.777 & 0.906 & 0.884 & 0.593 & 0.933 & 0.770 \\
 & Q variance shift & 0.714 & 0.989 & 0.750 & 0.812 & 0.994 & 0.809 & 0.765 & 0.996 & 0.798 \\
 & P point anomaly & 0.919 & 0.992 & 0.920 & 0.932 & 0.939 & 0.895 & 0.958 & 0.992 & 0.964 \\
 & C collective anomaly & 0.864 & 0.870 & 0.826 & 0.856 & 0.841 & 0.806 & 0.870 & 0.874 & 0.808 \\
 & Mean of eight & 0.711 & 0.864 & 0.702 & 0.797 & 0.852 & 0.802 & 0.751 & 0.876 & 0.766 \\
\bottomrule
\end{tabular}
\end{adjustbox}
\end{table}
\begin{table}[t]
\centering
\scriptsize
\setlength{\tabcolsep}{3pt}
\caption{Independent replication sample: mean balanced accuracy of the eight detectors at each level for the eight sets of the replication protocol. Corrected standard errors in parentheses, 5 folds. Tests: Table~\ref{tab:replication}.}
\label{tab:replication-full}
\begin{adjustbox}{max width=\textwidth}
\begin{tabular}{ll cccc}
\toprule
Set & Clf. & L1 & L2 & L3 & L4 \\
\midrule
TSFresh-771 & LR & 0.919 (0.003) & 0.885 (0.002) & 0.858 (0.001) & 0.835 (0.003) \\
TSFresh-771 + TDA-90 & LR & 0.935 (0.002) & 0.908 (0.001) & 0.885 (0.001) & 0.860 (0.003) \\
TSFresh top-100 & LR & 0.901 (0.004) & 0.861 (0.001) & 0.833 (0.002) & 0.814 (0.003) \\
union top-100 & LR & 0.926 (0.003) & 0.895 (0.001) & 0.866 (0.003) & 0.837 (0.003) \\
TSFresh-771 + WS-24 & LR & 0.923 (0.002) & 0.893 (0.002) & 0.865 (0.001) & 0.841 (0.005) \\
TSFresh-771 + WS-24 + TDA-90 & LR & 0.940 (0.003) & 0.911 (0.002) & 0.887 (0.001) & 0.863 (0.004) \\
TSFresh-771 + WS-48 & LR & 0.931 (0.003) & 0.902 (0.002) & 0.875 (0.001) & 0.850 (0.004) \\
TSFresh-771 + WS-48 + TDA-90 & LR & 0.940 (0.003) & 0.914 (0.001) & 0.889 (0.001) & 0.865 (0.004) \\
\midrule
TSFresh-771 & HGB & 0.945 (0.003) & 0.913 (0.001) & 0.887 (0.002) & 0.863 (0.002) \\
TSFresh-771 + TDA-90 & HGB & 0.955 (0.001) & 0.929 (0.001) & 0.900 (0.001) & 0.875 (0.002) \\
TSFresh top-100 & HGB & 0.940 (0.001) & 0.905 (0.001) & 0.873 (0.001) & 0.850 (0.001) \\
union top-100 & HGB & 0.951 (0.002) & 0.923 (0.001) & 0.889 (0.001) & 0.864 (0.003) \\
TSFresh-771 + WS-24 & HGB & 0.946 (0.001) & 0.915 (0.001) & 0.887 (0.002) & 0.867 (0.002) \\
TSFresh-771 + WS-24 + TDA-90 & HGB & 0.954 (0.002) & 0.930 (0.001) & 0.900 (0.002) & 0.878 (0.003) \\
TSFresh-771 + WS-48 & HGB & 0.951 (0.002) & 0.923 (0.002) & 0.895 (0.002) & 0.871 (0.003) \\
TSFresh-771 + WS-48 + TDA-90 & HGB & 0.958 (0.002) & 0.932 (0.001) & 0.903 (0.002) & 0.878 (0.001) \\
\bottomrule
\end{tabular}
\end{adjustbox}
\end{table}
\clearpage

\section*{Acknowledgements}
This work was supported in part through computational resources and services provided by the
Institute for Cyber-Enabled Research at Michigan State University.

\section*{Funding}
This work was supported by the European Union's Horizon Europe research and innovation programme
[Marie Skłodowska-Curie grant agreement number 101271995]; and the Scientific and Technological
Research Council of Türkiye (TÜBİTAK) [grant number 124F095]. The funders had no role in the study
design; in the collection, analysis and interpretation of data; in the writing of the report; or
in the decision to submit the article for publication.

\section*{Data availability}
We generated the main, replication and controlled event-position samples with
BeTiSe~0.6.0 \citep{betise2026}. The external evaluation also used GutenTAG and simulations
of stochastic volatility and Markov-switching variance. The generated series and the
extracted features are archived on Zenodo, \url{https://doi.org/10.5281/zenodo.25496345}. The code,
the simulation settings, the replication protocol, and the results are archived on Zenodo,
\url{https://doi.org/10.5281/zenodo.25497753}, and available at
\url{https://github.com/ismailguzel/tda-nonstationarity-code}.

We also provide the source code for TimeSeriesLens, an interactive application for
exploring the eight mechanisms in individual time series. The application runs locally
and uses classifiers trained specifically for this purpose.
The source code is available at \url{https://github.com/ismailguzel/TimeSeriesLens}
and the pretrained classifiers at \url{https://huggingface.co/iguzel/TimeSeriesLens-HGB-861-W}.

\section*{Declaration of competing interest}
The authors declare that they have no known competing financial interests or personal
relationships that could have appeared to influence the work reported in this paper.

\section*{Declaration of generative AI and AI-assisted technologies in the manuscript preparation process}
During the preparation of this work the authors used Claude (Anthropic) for language editing,
for drafting text, and as a coding, analysis, and typesetting assistant. After using this tool, the authors reviewed and edited the
content as needed and take full responsibility for the content of the published article.

\end{document}